\documentclass[11pt]{article}

\usepackage[utf8]{inputenc}
\usepackage[T1]{fontenc}
\usepackage[british]{babel}
\usepackage[margin=1in]{geometry}
\usepackage{amsmath,amssymb,amsfonts}
\usepackage{graphicx}
\graphicspath{{figures/}}
\usepackage{booktabs}
\usepackage{array}
\usepackage{longtable}
\usepackage{xcolor}
\usepackage[round,authoryear]{natbib}
\usepackage{enumitem}
\usepackage{caption}
\usepackage{float}
\usepackage{placeins}
\usepackage{hyperref}
\usepackage{url}
\usepackage{cleveref}

\hypersetup{
  colorlinks=true,
  linkcolor=blue!50!black,
  citecolor=green!40!black,
  urlcolor=blue!60!black,
  pdftitle={Pretraining and Fine-Tuning Behaviour Language Models for Goal-Conditioned Control},
  pdfauthor={Piotr Bednarski, Maciej Pająk, Przemek Witaszczyk},
}
\newcommand{\Voc}{\mathcal{V}}
\newcommand{\policy}{\pi_\theta}
\newcommand{\pp}{\,pp}

\title{\textbf{Pretraining and Fine-Tuning Behaviour Language Models\\
for Goal-Conditioned Control}}

\author{
  Piotr Bednarski \\ \texttt{1piotrbednarski1@gmail.com}
  \and
  Maciej Pająk \\ \texttt{maciej8pajak8@gmail.com}
  \and
  Przemek Witaszczyk\textsuperscript{\dag} \\ \texttt{przemyslaw.witaszczyk@uj.edu.pl}
}
\date{Department of Physics, Astronomy and Applied Computer Science\\
Jagiellonian University, Kraków, Poland}

\begin{document}
\maketitle
\begingroup\renewcommand{\thefootnote}{\dag}%
\footnotetext{Corresponding author.}\endgroup

\begin{abstract}
Large language models are pretrained on next-token prediction and refined by reinforcement
learning, a procedure that does not require the data to be language. We apply it to the
behaviour of an agent and ask whether the resulting model can control the agent. The data
originate from a synthetic crafting world, designed for this purpose, in which every move and
every action is a single token and any episode can be replayed and verified exactly. A
$290$M-parameter decoder is pretrained from scratch on two million
goal-conditioned episodes constructed by a planner, without exploration, rewards or
observations of the world. Prompted with a list of goals, the model completes
$19.5\%$ of held-out missions, each comprising about seventeen goals and two
thousand tokens, in a single attempt and without violating any rule. Within
$64$ attempts it solves $99\%$ of them. The position of the agent, which is
never given to the model, can be read out linearly from its activations.
Fine-tuning with Group Relative Policy Optimization, rewarded by the world's replay checker,
raises single-attempt success to $50\%$ ($41$ to $53\%$ across three pretraining runs), and
about half of this gain can also be obtained by continuing pretraining on complete episodes. On
a larger pool of goals, fine-tuning improves success on all five independently generated
worlds, by $8.9$ percentage points on average. It acts mainly by making single attempts more
reliable, with no measurable dependence on the form of the reward, whereas imitation of the
model's own successes yields a much smaller gain. Missions containing pairs of goals that were
withheld from training are solved $40$ to $45\%$ less often, a deficit that persists after
fine-tuning. The
results indicate that the training procedure of language models transfers to
the open-loop control of an agent in a known, deterministic world.
\end{abstract}

\section{Introduction}
\label{sec:intro}

Large language models (LLMs) are neural networks based on the Transformer
architecture \citep{vaswani2017attention}, trained and fine-tuned on datasets
that originate from various forms of language, such as human or programming
languages. Nothing in the LLM paradigm, however, requires the data to be an
actual language. In this paper we develop and train an LLM-like model on
tokenised sequences of actions performed by an agent in a purpose-built
environment, which is designed to provide a consistent dataset compatible with
a language-like learning scheme.

LLMs are trained in stages, and each stage places a requirement on the data. In
pretraining, a decoder-only transformer learns to predict the next token of a
large corpus \citep{radford2019gpt2,brown2020gpt3}. This requires a large
number of sequences over a finite vocabulary, with regularities that can be
inferred from the preceding tokens. The pretrained model is then addressed
through a prompt, and the beginning of a sequence must therefore determine what
is to follow. Finally, the model is refined by reinforcement learning (RL),
increasingly with rewards computed by a program that verifies the output
\citep{ouyang2022instructgpt,lambert2024tulu3,deepseek2025r1}. For this stage it
must be possible to score a generated sequence.

The behaviour of an agent can meet these requirements. An agent that moves and
acts in discrete steps produces a sequence of symbols from a finite set. The
rules of its environment determine which symbols may follow a given history,
much as a grammar constrains the words of a sentence, and a list of goals can
serve as the prompt. In contrast to text, the generated sequence can be executed
by the environment, and a model that continues such sequences correctly thereby
controls the agent. We refer to a model of this kind as a \emph{behaviour
language model} and ask two questions. Can a decoder-only transformer acquire
control of an agent from recorded behaviour alone, with no encoder and no
description of the state of the environment? Does a fine-tuning method developed
for LLMs improve the control that it has acquired?

Such a model needs a corpus of behaviour. In a typical RL problem the data are
produced by the agent itself, which has to balance the exploration of its
environment against the exploitation of what it has already learned
\citep{sutton2018rl}. We invert this approach. Instead of relying on the agent
to generate a rich dataset, we construct representative outcomes of its
endeavours top-down, starting from the goals that are to be achieved. The corpus
is then obtained without an interactive simulator and without the very large
number of runs through the environment that learning by exploration typically requires.

\begin{figure}[t]
\centering
\includegraphics[width=0.62\textwidth]{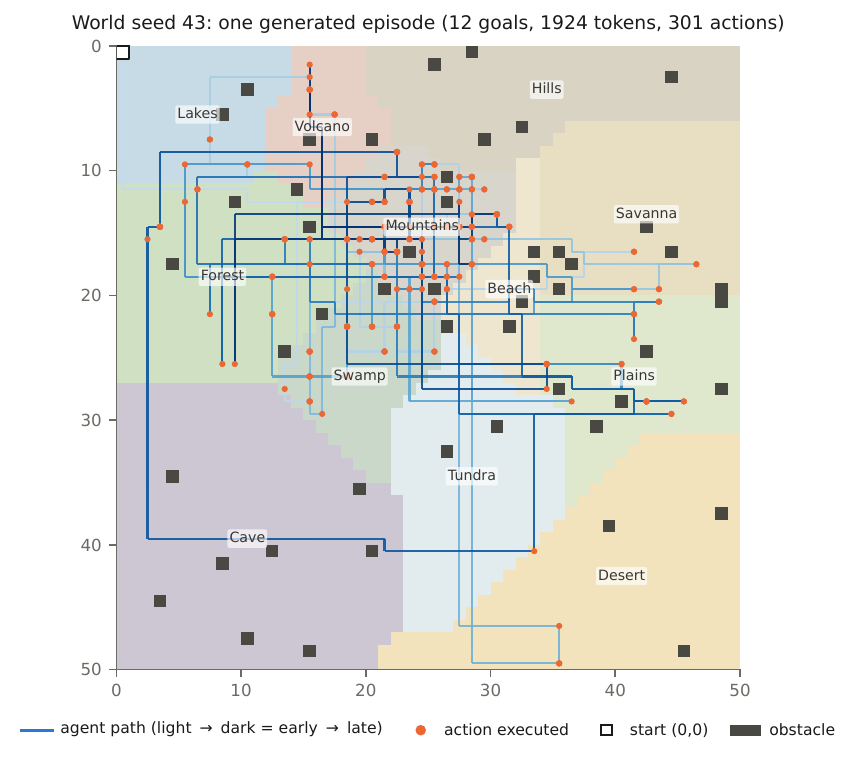}
\caption{A world (seed $43$). Colours mark the twelve biomes, and dark squares are
obstacles. Overlaid is one episode generated by the pretrained model that the
replay checker accepts without a single violation: $12$ goals, $1{,}924$
tokens, drawn from light to dark in order of travel, with the cells where
actions were executed highlighted. Long walks between resource sites alternate
with short bursts of crafting.}
\label{fig:world}
\end{figure}

For this purpose we constructed a synthetic world in which the requirements
stated above are met by design (\cref{fig:world}). The agent moves on a grid
divided into biomes, gathers resources and crafts objects from them. Many
objects are needed for further crafting, so that a single goal requires a chain
of actions at different places on the map, and the correct next step can depend
on events far back in the sequence. Every move and every action is one token. A
planner writes correct episodes for arbitrary lists of goals, which we call
\emph{missions}, and in this way supplies a corpus of the necessary size. Since
the world is symbolic and deterministic, a short program, the \emph{replay
checker}, can execute a completed token sequence and establish whether all goals were
achieved and whether any rule was violated. The checker certifies the corpus,
provides the reward for fine-tuning and defines the measure of success, without
a learned reward model or human judgement.

Within this world we follow the training procedure of LLMs as closely as
possible. A model with $290$M parameters is pretrained from scratch on two
million episodes written by the planner and is then fine-tuned with Group
Relative Policy Optimization \citep[GRPO;][]{shao2024deepseekmath}, a method
introduced for mathematical reasoning in language models. The input of the model
consists of the list of goals and of the moves and actions that it has generated
so far. The position and the inventory of the agent are not provided and have to
be inferred from this history. The approach differs in this respect from earlier
applications of sequence models to control, such as Decision Transformer and
Trajectory Transformer \citep{chen2021decision,janner2021trajectory}, whose
sequences contain observed states and returns or rewards. Imitation of
demonstrations followed by RL is an established technique in games and control
\citep{silver2016alphago,vinyals2019alphastar,baker2022vpt,chevalier2019babyai}.
What we examine is whether the methodology of language modelling carries over to
behaviour with little modification.

Both questions are answered in the affirmative. Given only the list of goals,
the pretrained model completes $19.5\%$ of held-out missions, with about
seventeen goals and two thousand tokens each, without a single violation. Its
principal weakness is reliability, as it solves $99\%$ of the missions within
$64$ attempts. Fine-tuning with GRPO raises single-attempt success to $50\%$
($41$ to $53\%$ across three pretraining runs). To test whether the improvement is specific
to one world and one set of goals, we repeated the training procedure with a larger
pool of goals on five independently generated worlds. The held-out missions then
contain large combinations of goals never performed together in training.
Fine-tuning improves success on each of the worlds, by $8.9$ percentage points (pp)
on average.

We also examine what the fine-tuning changes and what it depends on. It makes
success more reliable, while the range of missions that can be solved in
repeated attempts grows only slightly. The gain is insensitive to the form of
the reward. It is not reproduced by imitation of the model's own successful
episodes, but for the smaller pool of goals about half of it can be obtained by
further pretraining on complete episodes. When pairs of goals are withheld from
training, missions that contain them are solved markedly less often, and
fine-tuning raises their success only by the same factor as that of other
missions. The code is publicly available.

The study is intended as a test of feasibility. We do not compare the approach
with other methods of controlling an agent, and the reported success rates
characterise one model architecture in one family of worlds. Each model is
trained for a single known world and generates its episode open-loop, without
observing the world while acting. It can be regarded as an amortised planner for
that world \citep{ruoss2024amortized}. The five worlds serve as independent
replications and do not test transfer to unseen maps.

The paper is organised as follows. \Cref{sec:related} places the approach in the
context of related work. \Cref{sec:setup} specifies the world, the encoding of
behaviour as tokens, the replay checker and the corpora, and \cref{sec:method}
the model and its training. \Cref{sec:results} presents the results, and
\cref{sec:lessons,sec:limitations} discuss their implications and limitations.

\section{Related work}
\label{sec:related}

\paragraph{Sequence modelling for decision making.}
Decision Transformer and Trajectory Transformer recast offline RL as
conditional sequence modelling over returns, states and actions
\citep{chen2021decision,janner2021trajectory}. The underlying idea of conditioning behaviour on a desired outcome was stated earlier in upside-down RL \citep{schmidhuber2019udrl}, and \citet{brandfonbrener2022rcsl} analyse when
such return-conditioned supervised learning suffices. Gato trains a single
sequence model on many control and language tasks \citep{reed2022gato}, and
RT-1 and RT-2 encode robot actions as discrete tokens
\citep{brohan2022rt1,brohan2023rt2}. Goal-conditioned imitation without
rewards \citep{ghosh2021gcsl,emmons2022rvs}, prompting of a Decision
Transformer with task information \citep{xu2022promptdt} and online
fine-tuning after offline pretraining \citep{zheng2022onlinedt} are precedents
for parts of our design. Our model shares the sequence formulation with this line of work
but adopts the data format of language modelling, in which a prompt is followed
by the tokens to be generated. Its training data are written by a planner,
whereas offline RL typically learns from the logs of a policy.

\paragraph{Transformers trained on synthetic traces.}
Searchformer and Stream of Search train transformers on traces of search
procedures, including states that are expanded and later abandoned
\citep{lehnert2024searchformer,gandhi2024sos}, whereas our corpus records only
completed, correct behaviour. Procedure cloning imitates the intermediate
steps of a planner \citep{yang2022procedure}. Transformers trained on large
numbers of annotated chess positions play strongly without explicit search,
which \citet{ruoss2024amortized} describe as amortised planning. Several studies have found that
sequence models trained on moves alone form a representation of the underlying
state. A transformer trained on legal Othello moves develops an internal
representation of the board \citep{li2023othello}, and language models trained
on chess move sequences can track the board state
\citep{toshniwal2022chess}. We report a similar result for the position of the
agent. In contrast to model-based agents
\citep{ha2018worldmodels,hafner2023dreamerv3}, our model has no explicit world
model.

\paragraph{Agents in open-ended and crafting worlds.}
Imitation of expert or planner behaviour followed by RL underlies AlphaGo and
AlphaStar \citep{silver2016alphago,vinyals2019alphastar}, and BabyAI trains
instruction-following agents on demonstrations from a scripted planner
\citep{chevalier2019babyai}. Minecraft has been approached with video
pretraining \citep{baker2022vpt}, LLM-driven agents \citep{wang2023voyager}
and internet-scale data \citep{fan2022minedojo}, and Crafter and Craftax are
crafting benchmarks with achievement-based evaluation
\citep{hafner2022crafter,matthews2024craftax}. The world used here is considerably simpler than
these environments, in exchange for an exact verification of every episode. The interface through a list of goals is
motivated by goal-conditioned and hierarchical RL
\citep{sutton1999options,schaul2015uva,andrychowicz2017her}, and the
evaluation on unseen combinations of goals tests compositional generalisation
in the sense of SCAN and gSCAN \citep{lake2018scan,ruis2020gscan}.

\paragraph{Fine-tuning with rewards and preferences.}
RL from human feedback \citep{ouyang2022instructgpt,schulman2017ppo}, direct
preference methods such as DPO \citep{rafailov2023dpo}, and GRPO
\citep{shao2024deepseekmath} are standard methods for fine-tuning LLMs. RL with
verifiable rewards replaces the learned reward model with a program
\citep{lambert2024tulu3,deepseek2025r1}. Expert iteration and its variants for
LLMs fine-tune on the model's own filtered successes and are often competitive
with policy-gradient methods
\citep{anthony2017exit,zelikman2022star,gulcehre2023rest,havrilla2024teaching}.
Three observations from this literature bear on our experiments. A group of samples with
identical scores carries no group-relative advantage \citep{yu2025dapo,liu2025drgrpo},
including in multi-turn agents \citep{wang2025ragen}. A proxy reward can rise while the true
quality falls \citep{gao2022overoptimization}. RL fine-tuning may mainly sharpen what the base
model can already sample \citep{yue2025rlvrlimit}.
Methods for fine-grained credit assignment learn or estimate which parts of a
completion determined its outcome
\citep{lightman2023verify,wu2023finegrained,kazemnejad2025vineppo,feng2025gigpo,zhou2024archer}.
In our tokenisation the type of a token already indicates whether it can complete a goal.
RL fine-tuning has also been applied to robot action models
\citep{tan2025riptvla,li2025simplevlarl}, typically with a single success
signal per episode.

\paragraph{Variance in evaluation.}
Results in deep RL vary strongly with random seeds and environment instances
\citep{henderson2018matters,agarwal2021precipice}, and procedurally generated benchmarks use a distribution of layouts as the unit of evaluation
\citep{cobbe2020procgen}. Metrics that require every step of a long output to
be correct can make smooth per-token improvements appear abrupt
\citep{schaeffer2023mirage}, which bears on our comparison of loss and task
success. The accumulation of errors along a trajectory is a known difficulty of
imitation learning \citep{ross2011dagger}.

\section{Setup}
\label{sec:setup}

\subsection{The world}
\label{sec:setup:world}

A world is a $50\times50$ grid whose cells belong to one of twelve contiguous
biomes (Mountains, Forest, Lakes, Beach, Desert, Swamp, Plains, Tundra,
Savanna, Cave, Volcano and Hills), with a small number of cells occupied by
obstacles. The layout is produced by a seeded procedural generator, so that a
single integer determines a world. The agent starts at a fixed cell with an
empty inventory and moves one cell per step in the four cardinal directions.

Besides moving, the agent can execute $169$ different actions in place. Each
action is tied to one biome, consumes a multiset of resources from the
inventory and produces another. Mining coal, for example, is possible only in
the Mountains and consumes nothing, while firing bricks consumes clay and
coal. An action is \emph{legal} if the agent stands in the biome of the action
and holds the resources that it consumes, and a move is legal if the target
cell lies inside the grid and is not an obstacle. The actions fall into four
tiers according to the depth of their prerequisites, from $33$ gathering
actions with no prerequisites to $51$ actions with long prerequisite chains
(\cref{app:env}).

\begin{figure}[t]
\centering
\includegraphics[width=0.85\textwidth]{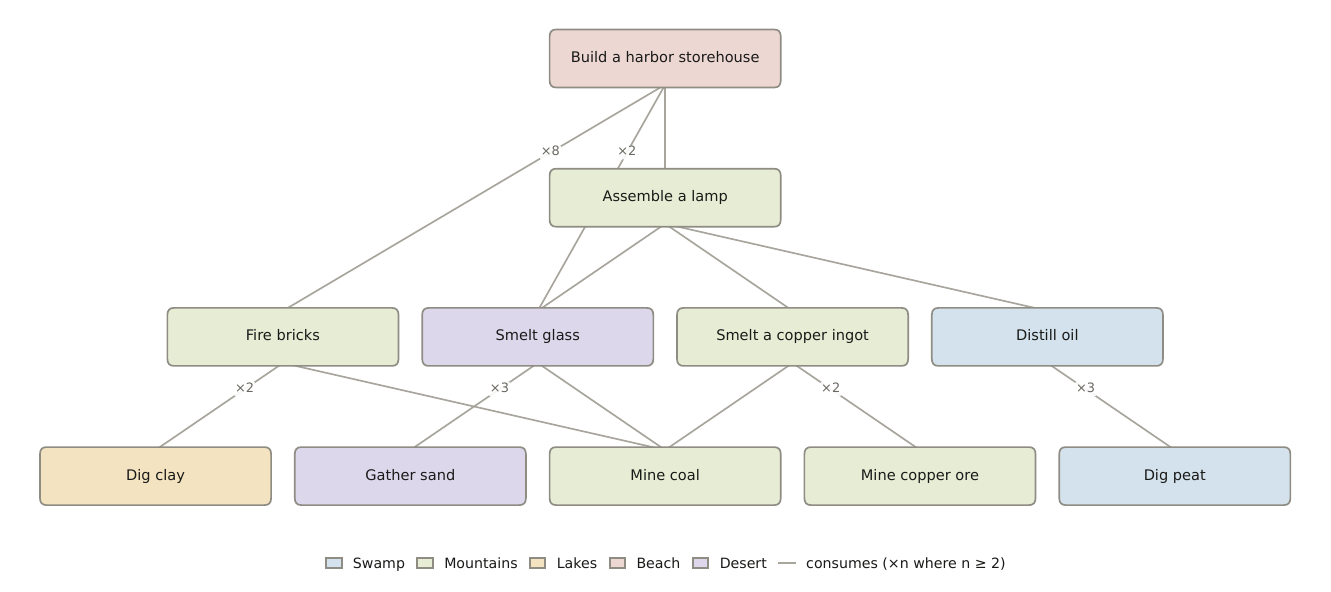}
\caption{One goal, fully expanded. ``Build a harbor storehouse'' is a single
entry in a mission, but achieving it requires eleven distinct actions at four
levels of dependency, executed in five biomes (box colours). Edges run from
consumer to producer and are labelled with the number of units consumed where
it exceeds one. The bottom row is raw gathering.}
\label{fig:goalexpansion}
\end{figure}

A \emph{goal} is an action that must be performed, and a \emph{mission} is a
list of distinct goals to be achieved in a single episode. All missions in this
paper draw their goals from the third tier. These goals are deep enough to
require several prerequisite actions each, and shallow enough for a mission of
about seventeen goals to fit into the context of the model.
\Cref{fig:goalexpansion} shows the expansion of one goal. The prerequisites of
different goals overlap, for instance when two goals require coal and can share
one trip to the Mountains, and the order in which the agent performs its work
therefore determines how far it has to walk. The task is long-horizon in the
sense that early choices constrain later ones.

\subsection{Behaviour as tokens}
\label{sec:setup:tokens}

Behaviour is written in a vocabulary $\Voc$ of $255$ integer ids. Ids $1$--$4$
are the four moves (up, right, down, left), ids $5$--$250$ are reserved for
actions, and ids $251$--$254$ are the special tokens \texttt{START},
\texttt{GOAL\_END}, \texttt{STOP} and \texttt{PAD}. An episode consists of a
goal prompt followed by a body,
\[
  [\texttt{START},\, g_1,\dots,g_k,\, \texttt{GOAL\_END}]\;\;
  v_1, v_2, \dots, v_T,\; \texttt{STOP}.
\]
Each $g_i$ is the id of a goal action, so that goals are requested with the
same ids that perform them, and the body $v_1,\dots,v_T$ interleaves moves and
actions. For example, the one-goal mission ``cut planks'' (id $51$, Forest,
consumes one log) is realised by
\[
  \underbrace{251,\;51,\;252}_{\text{prompt}}\;\Big|\;
  \underbrace{2,\;2}_{\text{right}\times2},\;
  \underbrace{6}_{\text{fell a pine: }+\text{log}},\;
  \underbrace{1}_{\text{up}},\;
  \underbrace{51}_{\text{cut planks}},\;
  \underbrace{253}_{\texttt{STOP}}.
\]
The rules that make this sequence valid, for instance that $6$ must precede
$51$ and that both must be executed on Forest cells, are not marked in the
sequence. Like the grammar of a language, they have to be learned from the
regularities of the corpus.

Movement is written one step per token, without run-length compression or
macro-actions. The sequences become long as a result, but every token is an
instruction that can be executed and checked on its own. A violation can be
located to an exact token, and the reward can be attributed to specific
positions (\cref{sec:method:grpo}). The state of the agent is
contained in the sequence only implicitly, its position as the sum of the moves
and its inventory as the cumulative effect of the actions.

Episodes occupy nearly the entire context of $2{,}048$ tokens. In the 34-goal
corpus (\cref{sec:setup:corpus}) the mean length of the body is $1{,}945$
tokens, of which $82\%$ are moves and about $355$ are actions.

\subsection{Replay checker and metrics}
\label{sec:setup:checker}

The replay checker executes a token sequence from the start state and tracks the
position, the inventory and the progress on each goal. It tests the legality of
every token and applies its effect. An illegal token leaves the state unchanged
and is recorded as one of eight types of violation
(\cref{tab:violation-types}), of which five refer to single tokens and three to
the episode as a whole.

The primary metric is \emph{strict success}, which requires that every goal is
achieved and that the episode contains no violation of any type. We call such
an episode \emph{flawless}. We also report \emph{goal success}, for which all
goals must be achieved but violations are permitted, the mean fraction of goals
achieved, the rates of legal moves and legal actions, and the number of
violations per episode. The \emph{valid prefix} is the fraction of an episode's
tokens that precede its first token-level violation.

Strict success is a demanding criterion, because it requires about two thousand
consecutive decisions to be correct. If each token were correct independently
with probability $0.9995$, only $0.9995^{2000}\approx37\%$ of the episodes would
be flawless. Metrics computed per token are therefore close to their ceiling for
any competent model, while strict success remains far from saturated.

\begin{table}[t]
\centering
\small
\begin{tabular}{llp{7.2cm}}
\toprule
\textbf{Violation} & \textbf{Scope} & \textbf{Raised when} \\
\midrule
move out of bounds          & token   & a move leaves the grid \\
move into obstacle          & token   & a move enters an obstacle cell \\
action in wrong biome       & token   & an action is executed outside its biome \\
action missing resources    & token   & the inventory lacks a consumed resource \\
invalid token               & token   & an unassigned or special id appears in the body \\
\midrule
goal not achieved           & episode & a required goal was never legally executed \\
stopped before goal         & episode & \texttt{STOP} was emitted with goals outstanding \\
budget exhausted            & episode & the generation budget ran out before \texttt{STOP} \\
\bottomrule
\end{tabular}
\caption{The eight violation types raised by the replay checker. Token-level
types can occur many times in one episode, whereas episode-level types occur
at most once.}
\label{tab:violation-types}
\end{table}

\subsection{Training corpora}
\label{sec:setup:corpus}

The training data are constructed top-down. A mission is sampled first, and a
planner then constructs a correct trajectory for it. The planner expands each
goal through the dependency graph into the actions that it requires and merges
the expansions, so that shared prerequisites are gathered once. It then
interleaves independent goals in random order and connects the action sites by
A$^\ast$ search around obstacles. A mission can be completed by many valid token
sequences, of which the corpus contains one, and every trajectory is verified by
the replay checker. Goals are added to a mission until its planned trajectory
would no longer fit in $2{,}048$ tokens. The number of goals per mission
therefore varies and depends on how close together their prerequisites lie.

We use two corpora of two million episodes each (\cref{tab:corpora}). The
\emph{34-goal corpus} is the main corpus of the study. It belongs to a single
world (seed $43$) with $154$ of the $169$ actions, whose third tier contains
$34$ goals. The \emph{49-goal corpus} uses the full action set with all $49$
third-tier goals. These goals are spread over eleven biomes, whereas $60\%$ of
the goal instances in the 34-goal corpus lie in the Mountains. The 49-goal
corpus was generated independently on five worlds (seeds $43$--$47$) that differ
only in their map. We refer to a world by its seed, as in ``world $44$''. World
$43$ has the same map as the world of the 34-goal corpus. The larger pool of
goals provides the stronger test of generalisation, for reasons discussed in
\cref{sec:results:gen}.

\begin{table}[t]
\centering
\small
\begin{tabular}{lcc}
\toprule
& \textbf{34-goal corpus} & \textbf{49-goal corpus} \\
\midrule
Goal pool / biomes holding goals & $34$ / $6$ & $49$ / $11$ \\
Goals per mission & mean $17.0$, range $9$--$24$ & mean $13.6$, range $7$--$24$ \\
Episodes / distinct missions & $2{,}000{,}000$ / $1{,}997{,}287$ & $2{,}000{,}000$ / $1{,}998{,}000$ \\
Possible missions (observed sizes) & $1.71\times10^{10}$ & $2.81\times10^{14}$ \\
Share of possible missions in the corpus & $0.0117\%$ & $7.1\times10^{-7}\%$ \\
Worlds & $1$ (seed $43$) & $5$ (seeds $43$--$47$) \\
\bottomrule
\end{tabular}
\caption{The two training corpora. Both use the same planner, tokenisation and training configuration.}
\label{tab:corpora}
\end{table}

\subsection{Evaluation}
\label{sec:setup:eval}

For each corpus we constructed two sets of held-out missions with the sampler of
the training corpus. They contain only missions whose set of goals does not
occur in training and whose planned trajectory replays without violation, so
that every held-out mission is solvable. The first set, of $1{,}000$ missions,
supplies the prompts for RL fine-tuning and is called the \emph{RL prompt set}.
The second, of $2{,}000$ missions disjoint from the first, is used in no training
stage and is called the \emph{evaluation set}. All main results refer to the
evaluation set.

Each mission is run with three prompt formats, namely the goal prompt alone
(\emph{goal-only}) and the goal prompt followed by the first $32$ or $128$ tokens
of the planner's reference trajectory. Unless stated otherwise, results are
pooled over the three formats, which gives $6{,}000$ episodes per model. One
episode is sampled per mission and format at temperature $1.0$ from the $20$ most
probable tokens. No mask is applied to illegal moves, wrong-biome actions or
unassigned ids, so that every error of the model reaches the replay checker.
Paired comparisons between models use McNemar's exact test on the shared
missions.

Generation is open-loop and ends at \texttt{STOP} or after a \emph{generation
budget} of $2{,}048$ new tokens. If the sequence reaches the length of the
context before that, generation continues on a sliding window that retains the
goal prompt and the most recent tokens. The first moves of the episode, from
which the position of the agent follows, are then no longer visible to the
model. This situation does not occur in pretraining, and its effect is
quantified in \cref{app:window}.

\section{Method}
\label{sec:method}

\subsection{Pretraining}
\label{sec:method:pretrain}

The model is a GPT-style decoder-only transformer. Apart from the vocabulary, it
contains no component specific to the environment. It has $18$ layers, a model
width of $1{,}152$, $18$ attention heads and $290$M parameters, with learned
absolute positional embeddings, pre-normalised blocks with GELU feed-forward
layers and an output layer tied to the token embedding. It is trained from
random initialisation to predict the next token of an episode,
\begin{equation}
\label{eq:pretrain}
\mathcal{L}_{\text{pre}}(\theta) \;=\;
\mathbb{E}_{(c,\,b)\sim\mathcal{D}}
\Big[-\sum_{t\in b}\log\policy\big(v_t \mid c,\, v_{<t}\big)\Big],
\end{equation}
where $c$ is the goal prompt and $b$ the body of an episode drawn from the corpus
$\mathcal{D}$. The goal prompt is part of the input but is not predicted, so that
the model learns to condition on goals and not to produce them.

Each training example consists of the goal prompt and the beginning of an episode, cut at a
point drawn uniformly at random, and episodes are drawn in proportion to their length. We refer
to this scheme as \emph{random truncation}. Prompts that contain the first tokens of a
reference trajectory are thereby part of the training distribution, and a single model serves
all three prompt formats. The token at position $j$ of an episode of length $L$ is a prediction
target with a probability of about $1-j/L$, so that the end of an episode, including
\texttt{STOP}, receives the least training signal. The consequences are examined in
\cref{sec:results:ft}.

Training runs for $50{,}000$ steps of $256$ examples and takes about two days on a single GPU.
Five per cent of each corpus is held out for validation, and validation losses are compared on
a fixed set of examples from this part, the \emph{fixed validation set}. The full configuration
and its choice are described in \cref{app:training}.

\subsection{Fine-tuning with GRPO}
\label{sec:method:grpo}

GRPO \citep{shao2024deepseekmath} replaces the learned value function of PPO-style
methods with a baseline computed from a group of samples. At each step we draw two
prompts from the RL prompt set and, for each prompt $c$, sample $G=8$ completions,
or \emph{rollouts}, $\tau_1,\dots,\tau_G\sim\policy(\cdot\mid c)$. The replay
checker assigns each rollout a reward $S$, defined below, and the rewards are
standardised within the group,
\begin{equation}
\label{eq:adv}
A_i = \frac{S(\tau_i)-\mu}{\sigma},
\end{equation}
where $\mu$ and $\sigma$ are the mean and standard deviation of
$S(\tau_1),\dots,S(\tau_G)$, and $A_i=0$ for all $i$ if $\sigma<10^{-6}$. One
gradient step is then taken on
\begin{equation}
\label{eq:loss}
\mathcal{L}(\theta) \;=\;
-\frac{1}{G}\sum_{i=1}^{G} A_i\,
\frac{1}{|M_i|}\sum_{t\in M_i}\log\policy\big(v^{(i)}_t\mid c,\, v^{(i)}_{<t}\big)
\;+\;\beta\,\mathrm{KL}\big(\policy\,\|\,\pi_{\text{ref}}\big),
\end{equation}
where $\pi_{\text{ref}}$ is the frozen pretrained model, $\beta=0.2$, and $M_i$ is
the set of token positions in rollout $i$ that receive credit. The KL term is the
exact divergence between the two next-token distributions, averaged over all
rollout tokens of the batch. Since each batch of samples is used for a single
gradient step, no importance ratio is needed, and \cref{eq:loss} amounts to
on-policy REINFORCE \citep{williams1992simple} with a group baseline. We retained
the standard normalisations by rollout length and by the standard deviation of the
group, which are known to introduce biases \citep{liu2025drgrpo}. The learning
rate is $10^{-6}$.

\paragraph{Reward.}
Because of the normalisation in \cref{eq:adv}, a reward is useful to the extent
that it distinguishes better from worse rollouts of the same prompt. The pretrained
model achieves all goals in about one attempt in five, so that a group of eight
rollouts typically contains both complete and incomplete episodes. We therefore
base the reward on the completion of the mission,
\begin{equation}
\label{eq:reward}
S(\tau) \;=\; \mathrm{clip}_{[0,1]}\big(\,0.6\,\mathrm{all}(\tau)
  + 0.4\,\mathrm{frac}(\tau) - 0.3\,\mathrm{mr}(\tau)\big).
\end{equation}
Here $\mathrm{all}(\tau)\in\{0,1\}$ indicates that every goal was achieved,
$\mathrm{frac}(\tau)\in[0,1]$ is the fraction of goals achieved, and
$\mathrm{mr}(\tau)\in[0,1]$ is the rate of actions attempted without the required
resources, the most common violation. The second term ranks incomplete episodes,
and the third penalises the dominant error. The legality of moves, the biome of an
action and the correct termination of the episode do not enter the reward.
Degenerate episodes are capped at a low score (\cref{app:training}).

\paragraph{Credit on action tokens.}
We take $M_i$ to be the positions of the action tokens in rollout $i$, so that moves
receive no policy-gradient credit, while the KL term covers every position. The
motivation is that only about one token in six can complete a goal or violate a
resource or biome rule. Failed episodes typically contain one or two wrong actions
late in an otherwise correct trajectory, and an advantage distributed over all
positions would mostly assign credit or blame to moves that were correct. Since the
policy-gradient term is an average over $M_i$, the choice of $M_i$ also determines
the weight of each credited token relative to the KL term. The two effects are
separated in \cref{sec:results:ft}.

\paragraph{Checkpoint selection and stopping.}
In prolonged fine-tuning the training reward can continue to rise while the policy
deteriorates \citep{gao2022overoptimization}. Every $25$ steps we therefore evaluate the policy on a fixed probe of $48$ prompts from the RL
prompt set, on which strict success has a standard error of about $7$\pp. The probe score is
the strict success on these prompts minus $0.01$ times the number of violations per episode. We
retain the checkpoint with the best score and stop the run when the score falls below $70\%$ of
its best value, when the KL divergence exceeds $1.0$, or after $500$ steps. In practice every
run was stopped within $200$ steps because its probe score had declined.

\section{Results}
\label{sec:results}

\subsection{Performance of the pretrained model}
\label{sec:results:base}

From the list of goals alone, the pretrained model, which we call the \emph{base model},
produces a flawless episode for $19.5\%$ of the missions in the evaluation set of the 34-goal
corpus (\cref{tab:regimes}). Extending the prompt by the first tokens of the reference
trajectory does not improve this result.

\begin{table}[t]
\centering
\small
\begin{tabular}{lrrrr}
\toprule
& \multicolumn{2}{c}{\textbf{Base model}} & \multicolumn{2}{c}{\textbf{After GRPO}} \\
\cmidrule(lr){2-3}\cmidrule(lr){4-5}
\textbf{Prompt format} & Strict & Goal & Strict & Goal \\
\midrule
goal-only                                & $19.50\%$ & $22.70\%$ & $49.73\%$ & $55.25\%$ \\
goals ${+}$ first $32$ reference tokens  & $18.30\%$ & $21.60\%$ & $53.80\%$ & $61.15\%$ \\
goals ${+}$ first $128$ reference tokens & $18.70\%$ & $21.45\%$ & $55.12\%$ & $62.75\%$ \\
\bottomrule
\end{tabular}
\caption{Strict and goal success by prompt format on the evaluation set of the
34-goal corpus ($2{,}000$ missions per cell). The fine-tuned columns are means
over three fine-tuning seeds (\cref{sec:results:ft}). The difference between
the two models is significant in each format (McNemar's test, $p<10^{-90}$ for fine-tuning seed $42$).}
\label{tab:regimes}
\end{table}

The model has learned the individual rules of the world almost perfectly. Of its moves,
$99.95\%$ are legal, compared with about $96\%$ for random moves from random cells, and of its
actions $99.2\%$. It achieves $92\%$ of the individual goals requested. Most missions
nevertheless fail, because a single error is sufficient, and the first error typically occurs
in the last tenth of the episode.

About one in five episodes grows longer than the context, after which the model no
longer sees its first moves. Collisions with obstacles, almost absent before this point, then become common, which suggests
that the model infers its position from its own moves. On missions constructed to leave room in
the context, strict success is about $5$\pp{} higher (\cref{app:window}).

\begin{figure}[t]
\centering
\includegraphics[width=0.92\textwidth]{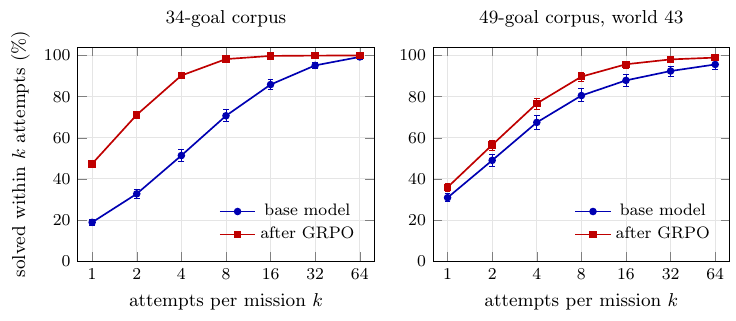}
\caption{Share of missions solved by at least one of $k$ attempts ($300$
missions of each evaluation set, $64$ samples per mission and model, goal-only
prompts). Bars are $95\%$ intervals over missions. The fine-tuned models are
the runs with fine-tuning seed $42$.}
\label{fig:passk}
\end{figure}

\paragraph{Repeated attempts.}
Almost every mission is within the reach of the base model when it is attempted repeatedly.
\Cref{fig:passk} gives the share of missions solved by at least one of $k$ attempts, estimated
from $64$ samples for each of $300$ evaluation missions. It rises from $19\%$ for a single
attempt to $71\%$ for eight and $99\%$ for $64$, so that performance is limited by the
reliability of the individual attempt. More conservative sampling does not increase this
reliability. At temperatures of $0.5$ and below, and with greedy decoding, the model falls into
repetition and solves no mission (\cref{app:decoding}).

\begin{figure}[t]
\centering
\includegraphics[width=0.92\textwidth]{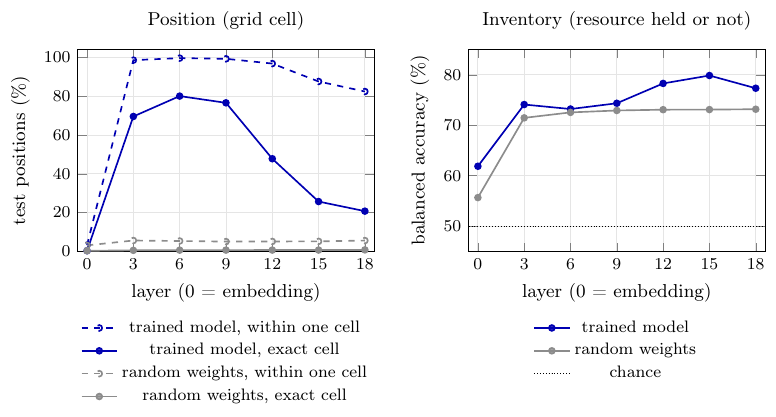}
\caption{Linear readouts of the agent's state from the activations of the
base model, by layer, on held-out episodes (34-goal corpus). Left: the grid
cell. Right: whether each of $80$ resources is held (balanced accuracy,
averaged over resources). Grey: the same readouts fitted to a network of the
same architecture with random weights.}
\label{fig:readout}
\end{figure}

\paragraph{Internal representation of position.}
We examined with linear readouts whether the activations of individual layers represent the
position of the agent, which the model can infer only from the moves that it has generated
(\cref{fig:readout}). In the middle layers the readout recovers the exact cell at
$70$ to $80\%$ of held-out positions, and a cell at most one step away at more than
$98\%$. The same readout fitted to a network with random weights recovers the exact
cell at fewer than $1\%$ of positions. The corresponding result for the inventory is
less conclusive, because much of the inventory can be read directly from the tokens
of the episode (\cref{app:readout}).

\begin{figure}[t]
\centering
\includegraphics[width=\textwidth]{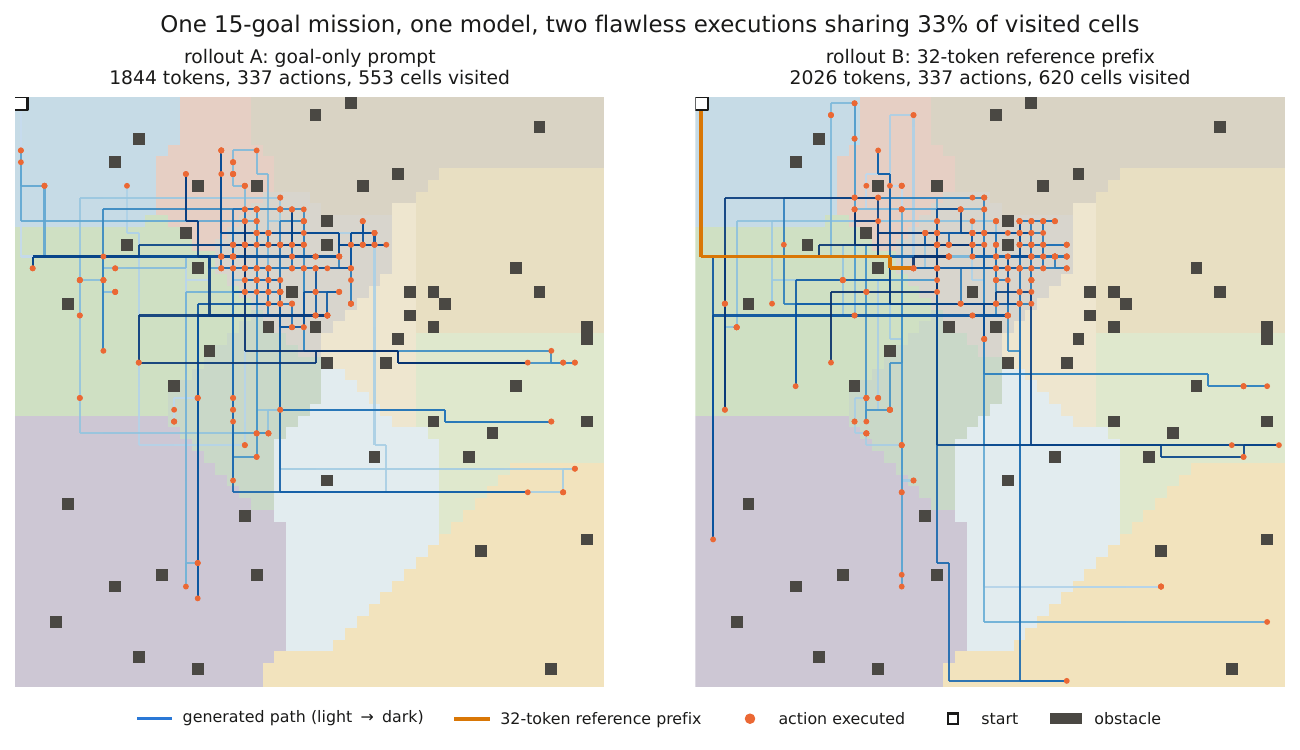}
\caption{Two flawless executions of the same $15$-goal mission by the base
model: from the goal list alone (left) and from a prompt that also contains the
first $32$ tokens of the reference trajectory (right, prefix in orange). Paths
are shaded from light to dark in order of travel, and dots mark executed
actions.
The two routes share $33\%$ of their visited cells.}
\label{fig:diversity}
\end{figure}

\paragraph{Diversity of solutions.}
Since the routes between action sites and the order of independent goals are free, a mission
admits many valid trajectories, and the models produce different ones in different attempts.
Two flawless executions of the same mission share a median of only $44\%$ of their visited
cells (missions of the RL prompt set). \Cref{fig:diversity} shows an example.

\subsection{Fine-tuning with GRPO}
\label{sec:results:ft}

Fine-tuning with GRPO raises strict success on the evaluation set from $19.5\%$ to
$49.7\%$ with the goal prompt alone (\cref{tab:regimes}), and from $18.8\%$ to
$52.9\%$ when the three prompt formats are pooled. Both figures are means over three fine-tuning seeds. For seed $42$ the gain is $32$\pp{} on
these unseen missions and $30$\pp{} on the RL prompt set, from which the training prompts were
drawn.

The improvement is concentrated in the failures that lower the reward
(\cref{tab:main,tab:violations}, one fine-tuning seed). The shares of episodes with a
missing-resource error, an unachieved goal or the premature stop that accompanies it each fall
by about half, whereas violations that do not enter the reward become slightly more frequent.
Wrong-biome actions and collisions with obstacles affect few episodes but are repeated about
twenty times once they occur, presumably because the model generates open-loop and receives no
indication that a move has failed.

\begin{table}[t]
\centering
\small
\begin{tabular}{lrrr}
\toprule
& \textbf{Base model} & \textbf{After GRPO} & $\boldsymbol{\Delta}$ \\
\midrule
Strict success & $18.83\%$ & $50.53\%$ & $+31.70$\pp \\
Goal success & $21.92\%$ & $57.03\%$ & $+35.12$\pp \\
Mean fraction of goals achieved & $92.40\%$ & $95.82\%$ & $+3.42$\pp \\
Valid prefix & $91.32\%$ & $95.83\%$ & $+4.51$\pp \\
Legal actions & $99.20\%$ & $99.42\%$ & $+0.21$\pp \\
Legal moves & $99.95\%$ & $99.92\%$ & $-0.03$\pp \\
Violations per episode & $5.29$ & $4.32$ & $-0.97$ \\
\midrule
\multicolumn{4}{l}{\emph{Not measured by rollouts}} \\
Next-token loss on the validation split & $0.6350$ & $0.6360$ & $+0.0010$ \\
Accuracy on reference action tokens & $30.0\%$ & $29.4\%$ & $-0.6$\pp \\
Position readout, exact cell (layer $6$) & $80.0\%$ & $80.2\%$ & $+0.2$\pp \\
\bottomrule
\end{tabular}
\caption{Base and fine-tuned model (fine-tuning seed $42$) on the evaluation
set of the 34-goal corpus ($6{,}000$ episodes per model, three prompt formats
pooled). The lower part gives three quantities that are computed without
rollouts: the loss on the fixed validation set, the accuracy in
predicting the action tokens of the reference trajectories, and the linear
readout of \cref{app:readout}.}
\label{tab:main}
\end{table}

\begin{table}[t]
\centering
\small
\begin{tabular}{lrrrr}
\toprule
& \multicolumn{2}{c}{\textbf{Base model}} & \multicolumn{2}{c}{\textbf{After GRPO}} \\
\cmidrule(lr){2-3}\cmidrule(lr){4-5}
\textbf{Violation} & \% episodes & per affected & \% episodes & per affected \\
\midrule
action missing resources & $78.0$ & $2.5$ & $39.6$ & $1.9$ \\
goal not achieved        & $78.1$ & $1.0$ & $43.0$ & $1.0$ \\
stopped before goal      & $73.8$ & $1.0$ & $35.6$ & $1.0$ \\
action in wrong biome    & $4.4$ & $20.6$ & $5.9$ & $23.3$ \\
move into obstacle       & $3.8$ & $19.6$ & $5.8$ & $19.5$ \\
move out of bounds       & $0.7$ & $20.8$ & $1.0$ & $23.9$ \\
budget exhausted         & $4.5$ & $1.0$ & $7.9$ & $1.0$ \\
invalid token            & $0.0$ & ---   & $0.0$ & --- \\
\bottomrule
\end{tabular}
\caption{Violations by type on the evaluation set of the 34-goal corpus: share
of episodes affected, and mean number of occurrences per affected episode.}
\label{tab:violations}
\end{table}

\paragraph{Reliability and reach.}
The improvement is largest when few attempts are allowed (\cref{fig:passk}). With a single
attempt the fine-tuned model solves $47\%$ of the $300$ missions, compared with $19\%$ for the
base model, and two of its attempts are equivalent to eight of the base model. Beyond four
attempts the difference decreases, and with $64$ attempts both models solve practically every
mission. On world $43$ of the 49-goal corpus, where the base model leaves more missions
unsolved, it narrows to about $3$\pp{} (\cref{tab:passk}). Fine-tuning thus acts mainly by
concentrating probability on behaviour that the base model already produces occasionally, as
has been reported for language models \citep{yue2025rlvrlimit}. The next-token loss, the
accuracy on reference action tokens and the readout of position, which are computed without
rollouts, do not register this change (lower part of \cref{tab:main}).

\paragraph{Further pretraining on complete episodes.}
The base model tends to fail late in an episode, and random truncation trains the end of an episode least (\cref{sec:method:pretrain}). Part of the gain might
therefore be obtained by supervised training that covers the ends of episodes better.
To examine this possibility, we continued pretraining for $5{,}000$ steps at the final
learning rate with training examples that always extend to the end of the episode.
Strict success rises from $18.8\%$ to $35.8\%$, whereas the same number of steps with random
truncation has no effect (\cref{tab:sampler}). About half of the gain from
fine-tuning this base model can thus be obtained without RL. When GRPO is applied after
the continuation, success increases by a further $15$\pp{} and reaches about the same
final level as before. On world $43$ of the 49-goal corpus the continuation yields about
$3$\pp, somewhat less than half of the gain from GRPO on that world.

Two models pretrained on complete episodes from the beginning, by contrast, solve only about
$5\%$ of the missions of the 34-goal corpus, far fewer than any model pretrained with random
truncation, and GRPO barely improves them (\cref{app:training}).

\begin{table}[t]
\centering
\small
\begin{tabular}{lrr}
\toprule
& \textbf{34-goal corpus} & \textbf{49 goals, world $43$} \\
\midrule
Base model & $18.83\%$ & $31.88\%$ \\
\quad continued with random truncation & $17.97\%$ & $31.30\%$ \\
\quad continued on complete episodes & $35.82\%$ & $34.55\%$ \\
\midrule
GRPO from the base model & $52.9\%$ & $38.1\%$ \\
GRPO from the model continued on complete episodes & $50.6\%$ & \multicolumn{1}{c}{---} \\
\bottomrule
\end{tabular}
\caption{Strict success after $5{,}000$ further pretraining steps, with random truncation or on complete episodes, and after GRPO (evaluation sets,
prompt formats pooled). GRPO entries are means over three fine-tuning seeds,
and over two in the last row.}
\label{tab:sampler}
\end{table}

\paragraph{Form of the reward and placement of credit.}
We varied the reward and the assignment of credit separately, with three fine-tuning
seeds per variant (\cref{tab:ablation}). A binary reward that only distinguishes flawless episodes from all others, and two denser
rewards computed by the same checker, lead to a strict success of $52$ to $56\%$, statistically
indistinguishable from the main configuration. A likely reason is that the normalisation in
\cref{eq:adv} removes the level and scale of the reward and retains only the relative
differences within a group, and the rewards rank the rollouts similarly
(\cref{tab:rewardstats}).

The choice of credited tokens acts mainly through the relative weight of the policy-gradient
and KL terms. Since five tokens in six are moves, averaging the policy-gradient term over all
tokens of a rollout instead of its action tokens reduces the weight of each action token by a
factor of about six. The gain then falls from $+34$ to $+9.5$\pp, and on world $43$ of the
49-goal corpus from $+6.2$ to $+0.9$\pp. When the original weight is restored while the moves
remain credited, the gain is $+30$\pp, statistically compatible with the main configuration
($95\%$ interval of the difference $-13$ to $+5$\pp). Crediting the moves has no detectable
effect of its own.

\begin{table}[t]
\centering
\small
\begin{tabular}{llrr}
\toprule
\textbf{Reward} & \textbf{Credit} & \textbf{Strict success} & \textbf{Gain} \\
\midrule
\Cref{eq:reward} (main configuration) & action tokens & $52.9\pm2.3\%$ & $+34.1$ \\
binary: flawless episode or not & action tokens & $53.7\pm4.3\%$ & $+34.8$ \\
dense: success blended with quality terms & action tokens & $56.5\pm1.4\%$ & $+37.6$ \\
dense: goal completion and resource legality & action tokens & $51.6\pm3.8\%$ & $+32.8$ \\
\midrule
\Cref{eq:reward} & all tokens & $28.3\pm2.1\%$ & $+9.5$ \\
\Cref{eq:reward} & all tokens, weight matched & $48.6\pm5.2\%$ & $+29.8$ \\
\bottomrule
\end{tabular}
\caption{Fine-tuning with different rewards and credit assignments (34-goal
corpus, evaluation set, prompt formats pooled). Entries are the mean $\pm$
standard deviation over three seeds, and the gain is in percentage points
over the base model's $18.83\%$. In the last row the policy-gradient term
is the sum over all tokens divided by the number of action tokens, so that
each token has the weight of an action token in the main configuration.}
\label{tab:ablation}
\end{table}

\paragraph{Imitation of successful episodes.}
GRPO learns from the contrast between better and worse rollouts. A simpler alternative, which has been effective for language models \citep{zelikman2022star,havrilla2024teaching}, is to train on the better rollouts only. We examined two forms of it, described in \cref{app:selfdist}. In the first, we
repeatedly sampled rollouts, retained the flawless ones and continued pretraining on a
mixture of these and the original corpus. Three such rounds gained at most $3.9$\pp.
When the loss on the retained rollouts was restricted to action tokens, the first round
gained $11.6$\pp, about a third of the gain from GRPO, but the model collapsed in the
third round. In the second form, we kept the GRPO procedure and replaced the advantages
by non-negative weights, so that poor rollouts are ignored instead of being made less
likely. None of the six runs improved on the base model by more than about $2$\pp, and
four ended below it. The negative weights of poor rollouts, or the larger number of rollouts that enter each step,
thus appear to account for a substantial part of the effect of GRPO (\cref{app:selfdist}).

\subsection{Generalisation and replication}
\label{sec:results:gen}

\paragraph{Novelty of the held-out missions.}
The corpora contain only a minute fraction of the possible missions, and none of the
held-out missions occurs in training. A mission that is new as a whole may nevertheless
consist of familiar combinations of goals. We therefore computed the share of all subsets of $m$ goals that are expected to occur together
in at least one training mission if goals are drawn uniformly (\cref{tab:subsets}). In the
34-goal corpus all subsets of up to fourteen goals are expected to be covered, so that its
held-out missions are new selections of familiar combinations. In the 49-goal corpus full
coverage ends at eight goals, and most subsets of twelve or more goals are not expected to
occur in training. This corpus serves to assess generalisation, although its missions may be
less novel than the calculation suggests, because goals that are cheap to reach are
over-represented.

\begin{table}[t]
\centering
\small
\begin{tabular}{lrrrr}
\toprule
& \multicolumn{2}{c}{\textbf{34-goal corpus}} & \multicolumn{2}{c}{\textbf{49-goal corpus}} \\
\cmidrule(lr){2-3}\cmidrule(lr){4-5}
\textbf{Subset size $m$} & possible & in training & possible & in training \\
\midrule
$8$  & $1.8\times10^{7}$ & $100\%$ & $4.5\times10^{8}$ & $100\%$ \\
$10$ & $1.3\times10^{8}$ & $100\%$ & $8.2\times10^{9}$ & $57.9\%$ \\
$12$ & $5.5\times10^{8}$ & $100\%$ & $9.2\times10^{10}$ & $2.5\%$ \\
$14$ & $1.4\times10^{9}$ & $100\%$ & $6.8\times10^{11}$ & $0.057\%$ \\
$16$ & $2.2\times10^{9}$ & $74.6\%$ & $3.3\times10^{12}$ & $9.5\times10^{-4}\%$ \\
\midrule
whole missions (counted) & --- & $0.0117\%$ & --- & $7.1\times10^{-7}\%$ \\
mean mission size & \multicolumn{2}{c}{$17.0$ goals} & \multicolumn{2}{c}{$13.6$ goals} \\
\bottomrule
\end{tabular}
\caption{Expected share of all goal subsets of size $m$ that occur together
inside at least one training mission, computed from the distribution of
mission sizes under uniformly drawn goals. The whole-mission row is counted
directly.}
\label{tab:subsets}
\end{table}

\paragraph{Replication on five worlds.}
We carried out the entire procedure, from the generation of the corpus to the
evaluation, on five worlds of the 49-goal corpus that differ only in their map, with the same settings and
three fine-tuning seeds per world. GRPO improves strict success in all fifteen runs (\cref{tab:seeds}). The mean gain per world
lies between $3.3$ and $14.9$\pp{} and averages $8.9$\pp{} ($95\%$ confidence interval across
worlds $3.3$ to $14.5$\pp). The gain differs less between the seeds of one world.

\begin{table}[t]
\centering
\small
\begin{tabular}{lrrrrr}
\toprule
& & \multicolumn{3}{c}{\textbf{After GRPO, fine-tuning seed}} & \\
\cmidrule(lr){3-5}
\textbf{World} & \textbf{Base model} & $42$ & $43$ & $44$ & \textbf{Mean gain} \\
\midrule
$43$ & $31.88\%$ & $37.88\%$ & $38.23\%$ & $38.07\%$ & $+6.2$ \\
$44$ & $43.37\%$ & $53.90\%$ & $55.05\%$ & $54.57\%$ & $+11.1$ \\
$45$ & $28.63\%$ & $43.23\%$ & $46.20\%$ & $41.15\%$ & $+14.9$ \\
$46$ & $32.50\%$ & $37.38\%$ & $35.20\%$ & $34.67\%$ & $+3.3$ \\
$47$ & $20.53\%$ & $29.90\%$ & $32.17\%$ & $26.48\%$ & $+9.0$ \\
\midrule
mean & $31.38\%$ & \multicolumn{3}{c}{$40.27\%$} & $+8.9$ \\
\bottomrule
\end{tabular}
\caption{Strict success on the evaluation sets of the 49-goal corpus
($6{,}000$ episodes per cell, prompt formats pooled), with a separate corpus and base model for each world. World numbers and fine-tuning seeds are unrelated. Gains are in percentage
points.}
\label{tab:seeds}
\end{table}

\paragraph{Variation between pretraining runs.}
The strict success of the five base models ranges from $21\%$ to $43\%$. To determine how much
of this range can arise from the randomness of training and not from the map, we pretrained two
further base models on world $43$ with different random seeds (\cref{tab:pretrainseeds}). The
three models differ by up to $15$\pp, two thirds of the range observed between the worlds, so
that a large part of the differences in \cref{tab:seeds} may originate in training.

Fine-tuning improves every one of these models. The gain lies between $6$ and $10$\pp{} on
world $43$ and between $17$ and $41$\pp{} on the 34-goal corpus, for which we also pretrained
two further models and where it is largest for the weakest base model. The size of the
improvement reported in \cref{sec:results:ft} depends on the pretraining run, whereas its sign
and order of magnitude do not.

\begin{table}[t]
\centering
\small
\begin{tabular}{lrrrrrr}
\toprule
& & & \multicolumn{3}{c}{\textbf{After GRPO, fine-tuning seed}} & \\
\cmidrule(lr){4-6}
\textbf{Pretraining run} & \textbf{Val.\ loss} & \textbf{Base model} & $42$ & $43$ & $44$ & \textbf{Mean gain} \\
\midrule
\multicolumn{7}{l}{\emph{49-goal corpus, world $43$}} \\
first  & reference & $31.88\%$ & $37.88\%$ & $38.23\%$ & $38.07\%$ & $+6.2$ \\
second & $-0.04\%$ & $33.45\%$ & $42.67\%$ & $43.97\%$ & --- & $+9.9$ \\
third  & $+0.14\%$ & $18.17\%$ & $27.27\%$ & $28.18\%$ & --- & $+9.6$ \\
\midrule
\multicolumn{7}{l}{\emph{34-goal corpus}} \\
first  & --- & $18.83\%$ & $50.53\%$ & $52.97\%$ & $55.15\%$ & $+34.1$ \\
second & --- & $24.97\%$ & $38.68\%$ & $44.98\%$ & --- & $+16.9$ \\
third  & --- & $13.72\%$ & $56.58\%$ & $52.93\%$ & --- & $+41.0$ \\
\bottomrule
\end{tabular}
\caption{Three pretraining runs on each of two corpora that differ in
their random seed: strict success on the evaluation set ($6{,}000$ episodes
per cell, prompt formats pooled) before and after fine-tuning. Gains are in
percentage points. For world $43$ the loss on the fixed validation set is given relative to
the first run. With the goal prompt alone, the mean after GRPO is $49.7\%$,
$41.1\%$ and $52.8\%$ for the three runs on the 34-goal corpus.}
\label{tab:pretrainseeds}
\end{table}

The gains on the 49-goal corpus are smaller than on the 34-goal corpus. Since the two corpora
differ not only in the novelty of their held-out missions but also in goal pool, action set,
mission size and base model, we studied the influence of novelty and of the quality of the base
model in two separate experiments on world $43$.

\paragraph{Goal pairs withheld from training.}
In the 49-goal corpus every pair of goals occurs together in some training mission. To
obtain missions that are new at the level of pairs, we selected ten pairs of frequent
goals with no crafting dependency between them and generated a corpus in which no
mission contains both goals of a pair. A base model was pretrained on this corpus and
fine-tuned with prompts that also exclude the pairs. We evaluated it on missions that
contain at least one withheld pair and on control missions that contain none
(\cref{tab:pairs,app:pairs}).

The base model solves $18.5\%$ of the missions with a withheld pair and $33.9\%$ of the control
missions, a relative reduction of $45\%$, or $40\%$ at equal numbers of goals. The base model
of the original corpus, which has seen the pairs in training, solves missions with and without
them almost equally often, so that the reduction can be attributed to the novelty of the pairs.
Fine-tuning raises the success on both sets by $24\%$ of its starting value. The benefit
extends to unseen combinations, but the relative deficit remains, even when every fine-tuning
prompt contains a withheld pair (last row of \cref{tab:pairs}).

\begin{table}[t]
\centering
\small
\begin{tabular}{lrr}
\toprule
& \textbf{With a withheld pair} & \textbf{Control missions} \\
\midrule
Base model & $18.52\%$ & $33.88\%$ \\
After GRPO, mean of five seeds & $22.87\%$ & $41.92\%$ \\
\quad range over seeds & $20.00$--$24.85\%$ & $37.22$--$45.88\%$ \\
Gain (percentage points) & $+4.4$ $[+1.7,+7.0]$ & $+8.0$ $[+2.8,+13.3]$ \\
Gain relative to the base model & $+24\%$ & $+24\%$ \\
\midrule
GRPO with the pairs in its prompts, three seeds & $22.64\%$ & $41.58\%$ \\
\bottomrule
\end{tabular}
\caption{Strict success when ten pairs of goals are withheld from pretraining
and, except in the last row, from the fine-tuning prompts (49-goal corpus, world $43$, $2{,}000$ missions per set,
prompt formats pooled). Intervals are $95\%$ $t$-intervals over five
fine-tuning seeds.}
\label{tab:pairs}
\end{table}

\begin{figure}[t]
\centering
\includegraphics[width=0.62\textwidth]{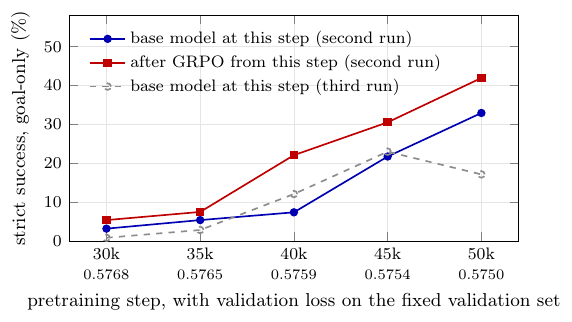}
\caption{Strict success of checkpoints of the second pretraining run, before
and after fine-tuning each of them with GRPO, and of checkpoints of the third
pretraining run (49-goal corpus, world $43$, evaluation set, goal-only
prompts, $2{,}000$ missions per point). The second line of the axis labels
gives the loss of each checkpoint of the second run on the fixed validation set.}
\label{fig:basequality}
\end{figure}

\paragraph{Quality of the base model.}
To examine how the gain depends on the starting point, we fine-tuned checkpoints of the
second pretraining run on world $43$, taken every $5{,}000$ steps from step $30{,}000$
(\cref{fig:basequality}). The ability to complete missions emerges late in pretraining, with a strict success of $3\%$ at
step $30{,}000$, $7\%$ at step $40{,}000$ and $33\%$ at the end. Fine-tuning adds about
$2$\pp{} to the two earliest checkpoints and between $9$ and $15$\pp{} to the later ones. It
appears to require a certain competence of the base model, beyond which the gain does not
increase with the strength of the base model (\cref{tab:pretrainseeds}). This would also
explain the negligible gains of the two models trained from scratch on complete episodes.

\section{Discussion}
\label{sec:lessons}

The experiments show that the procedure used to train language models yields a working
controller when the corpus consists of behaviour. The tokenisation is the only part of the
model that is specific to the world. Encoding one move or one action per token makes the
sequences long, but the model reads and writes the same instructions that the world
executes, and no separate representation of observations or actions is needed. It also
allows the replay checker to score any episode exactly and to locate each error. Coarser encodings, such as run-length-encoded movement, would shorten the
sequences and remain to be tested.

The approach replaces learning by exploration with the construction of a corpus. No agent
interacted with the world before or during pretraining, and each fine-tuning run was trained on at
most $3{,}200$ generated episodes, which were scored after their completion. The effort is shifted
to the construction of correct episodes, which presupposes a planner with full knowledge of the
world.

The effect of GRPO resembles what has been reported for language models. Fine-tuning makes
success more reliable and extends the range of attainable missions only slightly. Because
the reward is exact, the dependence on the design of the algorithm can be studied here
without the confounding influence of an imperfect reward model. The absolute level of a reward proved to be a poor guide to its usefulness, since a reward
close to saturation on the rollouts of the base model yields, within our statistical accuracy,
the same improvement as one far from it. The balance between the policy-gradient and KL terms
has a strong influence, and a seemingly minor change of normalisation removes most of the gain.

Small differences in the next-token loss can conceal large differences in task success.
Pretraining runs with different random seeds, checkpoints of the same run, and the model before
and after fine-tuning all provide pairs of models whose validation losses differ by less than
one per cent and whose strict success differs by $15$ to about $30$\pp. Loss and success are
mostly ordered consistently among models of the same world, but the loss is an average over
tokens, whereas strict success requires about two thousand consecutive tokens to be correct
\citep[cf.][]{schaeffer2023mirage}. Checkpoints of such models should be selected by rollouts
scored on the task.

The results also vary considerably between generated worlds and between pretraining runs on
the same world. A single pretraining run is not sufficient to assess a configuration, and
conclusions should rest on several layouts and several runs, as is customary for procedurally
generated RL benchmarks \citep{cobbe2020procgen,henderson2018matters,agarwal2021precipice}.

For a long task that is scored on complete success, the success rate of single attempts
measures reliability, and a model may appear far from competent although it solves nearly every
mission in repeated attempts. Reporting the success within $k$ attempts separates the two
quantities, and also shows what can be achieved by a system that is able to verify and retry.
Claims of compositional generalisation similarly require information about the coverage of goal
subsets in the training data. The held-out missions of the 34-goal corpus are new as a whole
but consist of familiar combinations, whereas missions that contain a new pair of goals are
solved markedly less often.

\section{Limitations}
\label{sec:limitations}

The study is confined to a synthetic, deterministic world that is known in advance and was
designed to provide data suitable for language-model training.
Perception, stochastic dynamics and partial observability are absent, and each of them would
affect an essential part of the method, namely the construction of a correct corpus, the exact
replay or the open-loop generation. Each model is trained for a single map, and we tested
neither transfer to unseen maps nor closed-loop control with observations. We also did not
compare the model with one that is given the position and inventory of the agent. The corpus
contains only correct behaviour, so that the model never observes the correction of an error.
The replay checker certifies the corpus, computes the reward and evaluates the models.
Aspects of behaviour that its rules do not cover are therefore not measured, and fine-tuning can degrade aspects that are measured but do not enter the reward.

The number of repetitions is small. Fine-tuning was repeated with
one to five seeds per configuration, and pretraining with three seeds on the 34-goal corpus
and on world $43$ only. Since separately pretrained models differ by up to $15$\pp{} for no
other reason than the random seed, all comparisons between such models, including those
between worlds, carry an uncertainty of this order. The rewards were compared on one corpus and one base model, and the credit assignments on two of each. With three fine-tuning seeds per variant, differences of about $10$\pp{} are not excluded. The experiment with withheld pairs uses one world and one
choice of ten pairs.

The training procedure leaves room for improvement. All fine-tuning runs deteriorated within
$200$ steps and were stopped by a criterion based on only $48$ prompts, so that the measured
gain depends in part on when a run was stopped. Pretraining used one model size and one
schedule, and its checkpoints, chosen without reference to task success, are not always the
best of a run. Continued training on complete episodes improves success, but we did not test
whether better-trained endings are the reason, and we cannot explain why models trained on
complete episodes from the beginning are much weaker. Episodes that outgrow the context cost an
estimated few percentage points of success, and neither longer contexts nor remedies for the
repetition at low sampling temperatures were examined. Finally, the linear readouts show that
the activations of the model represent the position of the agent, but not that the model makes
use of this representation.

\section{Conclusion}
\label{sec:conclusion}

We have applied the training procedure of large language models to a corpus of agent
behaviour. A decoder-only transformer, pretrained on episodes written by a planner without
rewards or states in its input, executes unseen missions with many goals from a prompt of
goal identifiers and tracks the position of the agent from its own output. Fine-tuning with
GRPO, with the replay checker of the world as the reward, raises its success in single
attempts from about one mission in five to about one in two, and improves it on each of five
independently generated worlds.

Fine-tuning mainly makes reliable what the pretrained model can already do. A substantial part
of the gain is also accessible to further supervised training, and the reduced performance on
combinations of goals that never occurred together in training persists after fine-tuning.
What fine-tuning can add depends on the pretraining corpus and on how episodes are sampled from
it.

The main open question is how far the approach extends beyond open-loop planning in a single
known world. We plan to study an encoder--decoder model, in which the encoder reads a
representation of the world, for example a graph encoding of the map, and the decoder
generates the behaviour. Further directions are closed-loop execution, in which the model
observes the consequences of its actions, stochastic and partially observed worlds, and the
application of the approach to established environments.

\section*{Acknowledgements}
We thank the ACK Cyfronet Helios Supercomputer Centre in Kraków, Poland, for
its generous support (grant number PLG/2026/019323).

\section*{Use of generative AI}
During the preparation of this work the authors used Claude (Anthropic) to assist with
writing and editing the text and with developing the code. The authors reviewed and edited
the output and take full responsibility for the content of the paper.

\bibliographystyle{plainnat}
\bibliography{references}

\appendix
\crefalias{section}{appendix}\crefalias{subsection}{appendix}
\section{Environment specification}
\label{app:env}

\begin{figure}[htbp]
\centering
\includegraphics[width=\textwidth]{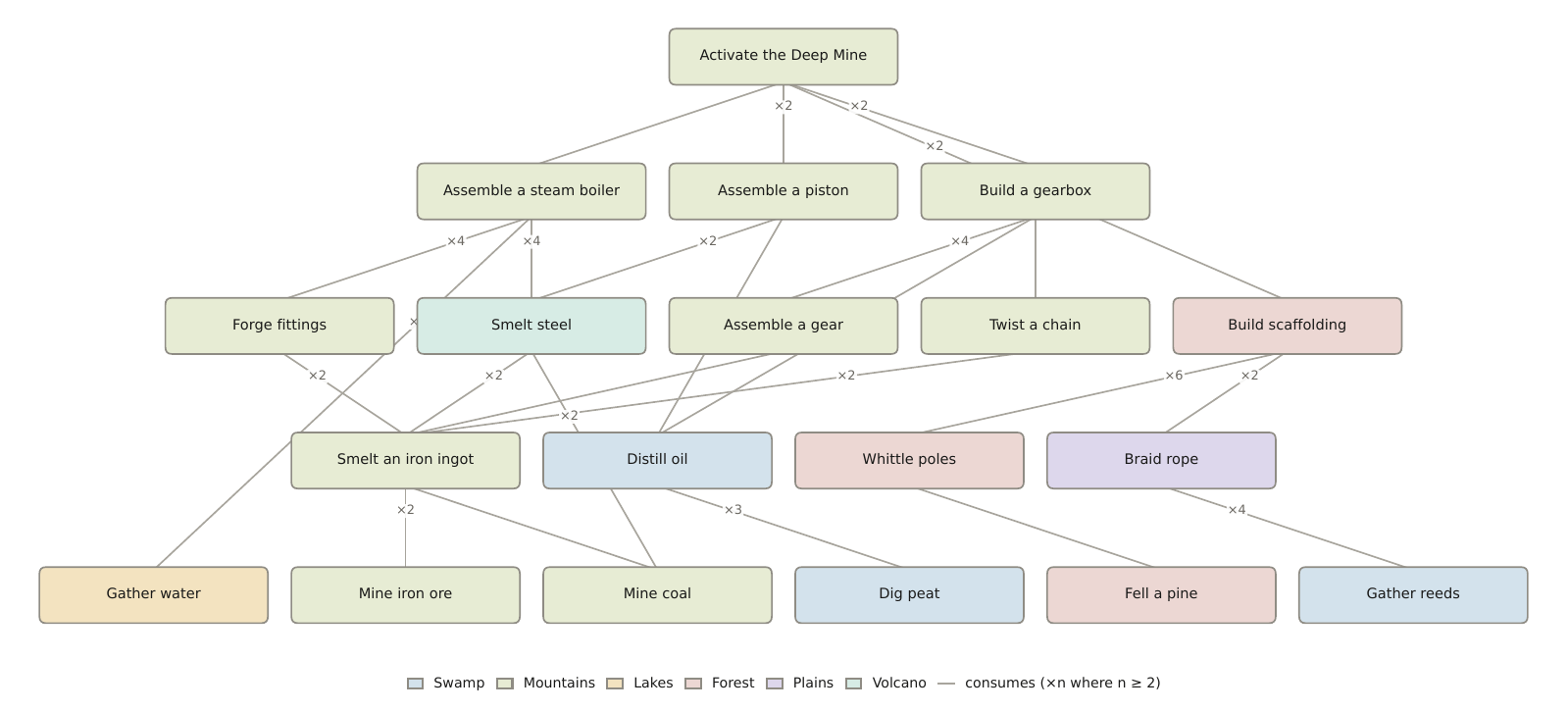}
\caption{Prerequisite closure of the fourth-tier goal ``Activate the Deep
Mine'', expanded down to raw gathering (where several actions produce a
resource, the one with the lowest id is shown). Boxes are actions coloured by
biome, and edges run from consumer to producer and are labelled with the number of
units consumed where it exceeds one. Nineteen actions on five levels in six
biomes.}
\label{fig:crafting-dag}
\end{figure}

\paragraph{Actions and goals.}
The full action set contains $169$ actions, each of which is tied to one of the twelve
biomes. According to the depth of their prerequisites they form four tiers, with $33$
gathering actions without prerequisites in the first tier and $36$, $49$ and $51$ actions in
the second, third and fourth. \Cref{fig:crafting-dag} shows the prerequisites of a
fourth-tier action, with the long chains, shared intermediate products and repeated trips
between biomes that are typical of the world. The missions of this paper use third-tier goals
only. The names of the actions serve the reader, as the model sees only integer ids. The
complete list of actions, with the biome and the consumed and produced resources of each, is
part of the code repository (\cref{app:repro}).

A goal is expanded recursively. For each resource that the goal action consumes, the required
number of units is obtained from some action that produces the resource, and the goal action is
then performed in its biome. Gathering actions consume nothing and end the recursion. The
choice of the producing actions, the interleaving of independent goals and the routes between
the action sites are not determined by the goal, which is why a mission has many valid
trajectories.

\paragraph{World generation.}
The start cell is $(0,0)$. The biomes are the Voronoi regions, under Manhattan distance, of
twelve randomly placed centres, one per biome, and a cell equidistant from two centres is
assigned to the lower-numbered biome. Fifty obstacle cells are drawn uniformly from all cells
except the start. The map depends only on the world seed.

\paragraph{Missions and planner.}
For each episode the pool of goals is shuffled, and goals are added in this order while the
episode still fits in the context. The prompt lists them in the same order. The planner
introduces randomness at three points:
\begin{itemize}[leftmargin=1.4em,itemsep=1pt]
  \item For each missing resource it draws a producing action uniformly from the three
    lowest-tier actions that yield it.
  \item It orders the plan by repeatedly selecting uniformly among the actions whose inputs
    are available. It then applies a random topological reordering that prefers, with
    probability $0.8$, an action in the same biome as the previous one.
  \item It executes actions in batches of one to five at a site. The site is a random
    passable cell within distance $3$ if the agent already stands in a suitable biome, and
    otherwise a random passable cell of that biome.
\end{itemize}
Routes between sites are shortest paths from a deterministic A$^\ast$ search.

\paragraph{Token ids.}
\Cref{tab:tokens} lists the vocabulary. The world of the 34-goal corpus uses a subset of $154$
actions, which omits $15$ actions of the third tier. The ids of the remaining actions are the
same as in the full set. Of the $246$ action ids, $92$ are unassigned in the world of the
34-goal corpus and $77$ in the worlds of the 49-goal corpus. Every episode is scored against
the action set of its own world.

\begin{table}[htbp]
\centering
\small
\begin{tabular}{ll}
\toprule
\textbf{Id} & \textbf{Meaning} \\
\midrule
$0$ & reserved, never used \\
$1$--$4$ & moves: up, right, down, left \\
$5$--$250$ & in-place actions ($246$ ids, $169$ assigned) \\
$251$ & \texttt{START}: opens the goal prompt \\
$252$ & \texttt{GOAL\_END}: closes the goal prompt \\
$253$ & \texttt{STOP}: ends the episode body \\
$254$ & \texttt{PAD}: padding \\
\bottomrule
\end{tabular}
\caption{The token vocabulary.}
\label{tab:tokens}
\end{table}

\section{Training and evaluation details}
\label{app:training}

\paragraph{Pretraining.}
\Cref{tab:hp} lists the configuration. The architecture was chosen manually. The optimisation
settings were selected with an Optuna search \citep{akiba2019optuna} that used a multivariate
tree-structured Parzen estimator over the ranges given in the table. The search minimised the
validation loss over $32$ trials of $8{,}000$ steps ($12$ distinct configurations) on an
earlier corpus of the same kind, with two million episodes and a pool of $70$ second- and
third-tier goals. The selected settings were used without change for both corpora of this
paper.

\begin{table}[!htb]
\centering
\small
\setlength{\tabcolsep}{4pt}
\begin{tabular}{l>{\raggedright\arraybackslash}p{0.39\textwidth}>{\raggedright\arraybackslash}p{0.25\textwidth}}
\toprule
\textbf{Setting} & \textbf{Value} & \textbf{Search range} \\
\midrule
\multicolumn{3}{l}{\emph{Architecture}} \\
Layers / width / attention heads & $18$ / $1{,}152$ / $18$ (head dimension $64$) & \\
Parameters & $289{,}579{,}392$ (output layer tied to embedding) & \\
Context / vocabulary & $2{,}048$ / $255$ & \\
Positional encoding & learned absolute & \\
Normalisation / activation & pre-layer-norm blocks, final layer norm / GELU & \\
Initialisation & $\mathcal{N}(0,\,0.02)$, biases zero & \\
\midrule
\multicolumn{3}{l}{\emph{Optimisation}} \\
Optimiser & AdamW, $\beta=(0.9,\,0.95)$ & \\
Peak learning rate & $4.73\times10^{-4}$ & $5\times10^{-5}$--$6\times10^{-4}$, log-uniform \\
Minimum learning rate & $1.79\times10^{-5}$ ($0.038$ of the peak) & $0.03$--$0.2$ of the peak \\
Schedule & linear warm-up ($3{,}478$ steps, $7.0\%$), cosine decay & warm-up $1$--$8\%$ of the steps \\
Weight decay & $0.0104$ & $0.01$--$0.3$ \\
Dropout & $0.0499$ & $0$--$0.2$ \\
Gradient-norm clip & $2.0$ & $\{0.5, 1, 2\}$ \\
Batch & $32$ sequences $\times$ $8$ accumulation steps & $\{64, 128, 256\}$ sequences \\
Steps & $50{,}000$ (about $6.7$ examples per episode) & \\
Validation & $5\%$ of the corpus, every $1{,}000$ steps & \\
Precision / hardware & \texttt{bfloat16} / one NVIDIA GH200, about $48$\,h & \\
\bottomrule
\end{tabular}
\caption{Pretraining configuration, shared by every corpus and world, with
the ranges of the hyperparameter search for the settings it covered.}
\label{tab:hp}
\end{table}

\paragraph{Additional pretraining runs.}
The second and third pretraining runs on world $43$ and on the 34-goal corpus
(\cref{tab:pretrainseeds}) differ from the first only in the random seed ($1042$ and $2042$
instead of $42$), which determines the initial weights and the order of the data. Two runs on
the 34-goal corpus with the same two seeds were trained on complete episodes
(\cref{sec:results:ft}). They solve $4.7\%$ and $4.9\%$ of the missions, and $5.5\%$ and
$6.3\%$ after GRPO (prompt formats pooled, means of two fine-tuning seeds). The run on the
corpus with withheld goal pairs (\cref{app:pairs}) uses seed $42$. The base models of worlds
$45$--$47$ were trained in two stages. Their runs were interrupted after $17{,}000$ to
$21{,}000$ steps and resumed with the same optimiser state and schedule, but with a new stream
of training examples.

\paragraph{Choice of base checkpoint.}
For the 34-goal corpus the base model is the checkpoint with the lowest validation loss, which
was saved $1{,}000$ steps before the end of the schedule, when the learning rate had already
reached its minimum. For the 49-goal corpus and for all further pretraining runs it is the
final checkpoint. Neither rule refers to task success, and the final checkpoint is not always
the best of its run (\cref{app:series}).

\paragraph{GRPO.}
\Cref{tab:grpo-hp} lists the settings of the main configuration. They were chosen on the 34-goal corpus and applied unchanged to all five worlds of the 49-goal
corpus, except that the first run on the 34-goal corpus used the mean reward as its probe
score. The variants of \cref{sec:results:ft} change only the
reward, the credit or the weights of the rollouts.

The KL term is averaged over all rollout tokens of the batch, so that longer rollouts carry
more weight. It is computed from the full next-token distributions, although the rollouts are
sampled from the $20$ most probable tokens, and with dropout active in the policy. When a
rollout is longer than the context, the training input retains the goal prompt, any reference
prefix and the most recent tokens. The random seed determines the order of the prompts and the
sampling of rollouts, but it does not make a run exactly repeatable (\cref{app:repro}).

\begin{table}[!htb]
\centering
\small
\begin{tabular}{lp{0.56\textwidth}}
\toprule
\textbf{Setting} & \textbf{Value} \\
\midrule
Prompts per step / rollouts per prompt & $2$ / $8$ \\
Advantage & standardised within the group, zero if its standard deviation is below $10^{-6}$ \\
Policy-gradient term & action-token positions only (ids $5$--$250$) \\
KL term & coefficient $0.2$ towards the frozen base model, all positions \\
Update & one gradient step per batch, no importance ratio or ratio clipping \\
Learning rate / gradient-norm clip & $10^{-6}$ / $0.5$ \\
Maximum number of steps & $500$ \\
Rollout sampling & temperature $1.0$, $20$ most probable tokens, dropout off, at most $2{,}048$ new tokens \\
Probe & $48$ fixed prompts, every $25$ steps, fixed decoding seeds \\
Probe score & strict success on the probe minus $0.01$ times probe violations per episode \\
Stopping & score below $0.7$ times its best value, or measured KL divergence above $1.0$ \\
Random seed & $42$ unless a table states otherwise \\
\bottomrule
\end{tabular}
\caption{GRPO settings of the main configuration.}
\label{tab:grpo-hp}
\end{table}

\paragraph{Course of the fine-tuning runs.}
The stopping rule ended every run between steps $50$ and $200$, and the selected checkpoint lay
between steps $25$ and $175$. The deterioration appears on the probe as an increase in violations, which in the fifteen runs
of \cref{tab:seeds} numbered $1$ to $11$ per episode at the selected step and $15$ to $76$ at
the last. On the evaluation set the last checkpoint was worse than the selected one in $17$ of
the $18$ runs for which both were evaluated, by $5.0$\pp{} on average (goal-only prompts). The
KL divergence per token remained below $0.11$ in all runs and never triggered the rule.

\paragraph{Rewards.}
The four rewards of \cref{tab:ablation} are computed by the replay checker and lie in $[0,1]$.
The first dense reward combines success with several measures of quality (valid prefix, legality
of moves and actions, progress towards the goals, efficiency), and the second contains only goal
completion and resource legality. All rewards are capped for degenerate episodes, at $0.15$ if
the episode contains an unassigned or special token, at $0.20$ if its first token is illegal, at
$0.25$ if it contains no action, and at $0.60$ if it stops before achieving any goal. The last
two caps have no effect on the reward of \cref{eq:reward}, which is zero for such episodes.

\Cref{tab:rewardstats} compares the rewards on rollouts of the base model. Their mean values
differ widely, but the three graded rewards order the rollouts of a group almost equally well.
The binary reward coincides with strict success and gives no signal for groups whose rollouts
all fail or all succeed.

\begin{table}[!htb]
\centering
\small
\begin{tabular}{lrrrr}
\toprule
\textbf{Reward} & \textbf{Mean} & \textbf{S.d.\ in group} & \textbf{Groups tied} & \textbf{Rank corr.} \\
\midrule
\Cref{eq:reward} (main configuration) & $0.47$ & $0.22$ & $0.1\%$ & $0.76$ \\
binary: flawless episode or not & $0.20$ & $0.29$ & $28.8\%$ & $1$ \\
dense: success blended with quality terms & $0.62$ & $0.15$ & $0.0\%$ & $0.72$ \\
dense: goal completion and resource legality & $0.90$ & $0.06$ & $0.1\%$ & $0.74$ \\
\bottomrule
\end{tabular}
\caption{The four rewards on $24{,}000$ rollouts of the base model (eight for
each mission of the RL prompt set in each prompt format). ``S.d.\ in group''
is the mean standard deviation within a group of eight, ``Groups tied'' the
share of groups in which all eight scores coincide, and ``Rank corr.''\ the
mean rank correlation between score and success in the $2{,}137$ groups that
contain both successes and failures.}
\label{tab:rewardstats}
\end{table}

\paragraph{Generation budget.}
The generation budget has little influence on the results. When both models of the
34-goal corpus are evaluated with a budget of $3{,}072$ tokens, almost no episode exhausts the
budget, and strict success changes by about one percentage point or less.

\FloatBarrier
\section{Additional results}
\label{app:results}

\subsection{Sampling temperature and repeated attempts}
\label{app:decoding}

\Cref{tab:decoding} compares decoding settings for the base model of the 34-goal corpus and the
fine-tuned model with seed $42$. At temperatures of $0.5$ and below neither model completes a
mission, and at temperature $0.7$ only a few missions are solved. The episodes consist of
repeated sequences and end when the generation budget is exhausted. Greedy decoding also fails
for both models on world $43$ of the 49-goal corpus. The restriction to the $20$ most probable
tokens has little influence on the results. Without it, the success of both models changes by
less than half a percentage point, and only one of the $4{,}000$ episodes contains a token that
is neither a move nor an assigned action.

\begin{table}[!htb]
\centering
\small
\begin{tabular}{lrrrr}
\toprule
& \multicolumn{2}{c}{\textbf{Base model}} & \multicolumn{2}{c}{\textbf{After GRPO}} \\
\cmidrule(lr){2-3}\cmidrule(lr){4-5}
\textbf{Decoding} & Strict & Budget spent & Strict & Budget spent \\
\midrule
greedy                         & $0.00\%$  & $100.0\%$ & $0.00\%$  & $100.0\%$ \\
temperature $0.3$, top-$20$    & $0.00\%$  & $100.0\%$ & $0.00\%$  & $100.0\%$ \\
temperature $0.5$, top-$20$    & $0.00\%$  & $99.8\%$  & $0.00\%$  & $100.0\%$ \\
temperature $0.7$, top-$20$    & $0.60\%$  & $91.5\%$  & $1.85\%$  & $96.1\%$ \\
temperature $1.0$, top-$20$ (standard) & $19.50\%$ & $9.2\%$ & $48.15\%$ & $16.7\%$ \\
temperature $1.0$, all tokens  & $19.10\%$ & $10.1\%$  & $47.80\%$ & $17.1\%$ \\
\bottomrule
\end{tabular}
\caption{Strict success and share of episodes that exhaust the generation
budget without emitting \texttt{STOP}, by decoding setting (34-goal corpus,
evaluation set, goal-only prompts, $2{,}000$ missions per cell).}
\label{tab:decoding}
\end{table}

The curves of \cref{fig:passk} are based on a random subset of $300$ missions from each
evaluation set, with $64$ independent samples per mission and model at the standard setting. If
$c$ of the $n=64$ samples of a mission are successful, at least one of $k$ samples drawn without
replacement is successful with probability $1-\binom{n-c}{k}/\binom{n}{k}$. The curves show the
average of this probability over the missions, and the intervals were obtained by resampling
missions. \Cref{tab:passk} lists the values.

\begin{table}[!htb]
\centering
\small
\begin{tabular}{rrrrrrr}
\toprule
& \multicolumn{3}{c}{\textbf{34-goal corpus}} & \multicolumn{3}{c}{\textbf{49-goal corpus, world $43$}} \\
\cmidrule(lr){2-4}\cmidrule(lr){5-7}
$k$ & Base & After GRPO & Difference & Base & After GRPO & Difference \\
\midrule
$1$  & $18.8$ & $47.3$ & $+28.5$ & $30.8$ & $35.9$ & $+5.1$ \\
$2$  & $32.7$ & $71.2$ & $+38.5$ & $49.0$ & $56.5$ & $+7.5$ \\
$4$  & $51.4$ & $90.3$ & $+38.9$ & $67.5$ & $76.7$ & $+9.2$ \\
$8$  & $70.7$ & $98.3$ & $+27.6$ & $80.5$ & $89.7$ & $+9.2$ \\
$16$ & $85.9$ & $99.8$ & $+13.9$ & $87.9$ & $95.8$ & $+7.9$ \\
$32$ & $95.2$ & $100.0$ & $+4.8$ & $92.5$ & $98.1$ & $+5.7$ \\
$64$ & $99.3$ & $100.0$ & $+0.7$ & $95.7$ & $99.0$ & $+3.3$ \\
\bottomrule
\end{tabular}
\caption{Share of missions (\%) solved by at least one of $k$ attempts, and
the difference in percentage points ($300$ missions per evaluation set,
goal-only prompts).}
\label{tab:passk}
\end{table}

\FloatBarrier
\subsection{Linear readouts of the agent's state}
\label{app:readout}

\paragraph{Method.}
We used $500$ goal-only episodes that the base model generated on the evaluation set of the
34-goal corpus, including failed ones, and passed each episode through the model again. At $64$
random positions per episode we recorded the activations after the embedding and after every
third layer, together with the true state of the world given by the replay checker, that is, the
cell of the agent and the number of units of each resource that it holds. For each layer we
fitted linear maps from the activations to the state. Ridge regression was used for the two
coordinates and for the resource counts, and logistic regression for whether a resource is held.
The latter was fitted for the $80$ resources that are held at between $1\%$ and $99\%$ of the
positions. The readouts were fitted on $80\%$ of the episodes, a tenth of which served to select
the regularisation strength, and tested on the remaining $20\%$ ($6{,}399$ positions). A
predicted cell is counted as exact if both coordinates round to the true values.

\paragraph{Position.}
The coordinates of the agent are almost perfectly linear in the activations of layers $3$ to $9$
($R^2\geq0.997$) and become less accurately decodable towards the output (\cref{tab:readout}).
A network with random weights reaches an $R^2$ of only $0.47$ and an exact-cell accuracy below
$1\%$. The position within the episode alone explains little of the variance ($R^2$ of $0.08$
and $0.02$ for the two coordinates), and readouts fitted to shuffled states have a negative
$R^2$. For the fine-tuned model the same episodes give accuracies
within one percentage point of those of the base model at every layer.

\begin{table}[!htb]
\centering
\small
\begin{tabular}{rrrrrrr}
\toprule
& \multicolumn{2}{c}{\textbf{Exact cell}} & \multicolumn{2}{c}{\textbf{Within one cell}} & \multicolumn{2}{c}{\textbf{Resource held}} \\
\cmidrule(lr){2-3}\cmidrule(lr){4-5}\cmidrule(lr){6-7}
\textbf{Layer} & Trained & Random & Trained & Random & Trained & Random \\
\midrule
$0$  & $0.4$  & $0.3$ & $3.2$  & $3.1$ & $61.9$ & $55.7$ \\
$3$  & $69.5$ & $0.6$ & $98.5$ & $5.6$ & $74.1$ & $71.5$ \\
$6$  & $80.0$ & $0.6$ & $99.6$ & $5.4$ & $73.2$ & $72.5$ \\
$9$  & $76.5$ & $0.7$ & $99.2$ & $5.1$ & $74.4$ & $72.9$ \\
$12$ & $47.7$ & $0.7$ & $96.8$ & $5.1$ & $78.3$ & $73.1$ \\
$15$ & $25.7$ & $0.7$ & $87.5$ & $5.2$ & $79.8$ & $73.1$ \\
$18$ & $20.7$ & $0.8$ & $82.4$ & $5.6$ & $77.3$ & $73.2$ \\
\bottomrule
\end{tabular}
\caption{Linear readouts by layer (\% of held-out positions, where
layer $0$ is the embedding). ``Resource held'' is the balanced accuracy averaged over $80$
resources, for which chance is $50\%$. ``Random'' is a network of the same
architecture with random weights.}
\label{tab:readout}
\end{table}

\paragraph{Inventory.}
Whether a resource is held can be decoded with a balanced accuracy of up to $79.8\%$, and
resource counts with an $R^2$ of up to $0.54$. The network with random weights already reaches
about $73\%$ and $0.35$, because the actions that produce and consume resources are part of the
context and their embeddings reach every layer. The evidence for a learned representation of the
inventory is accordingly weak.

\FloatBarrier
\subsection{Episodes exceeding the context}
\label{app:window}

The goal prompt of a mission with $k$ goals occupies $k+2$ positions. An episode longer than
$2{,}048-(k+2)$ tokens therefore exceeds the context. Each further token is then predicted from the
goal prompt and the most recent $2{,}048-(k+2)$ tokens of the episode, with positions renumbered
from zero. On the 34-goal corpus and on world $43$ of the 49-goal corpus this happens in about one
fifth of the episodes of the base models and in three out of ten episodes of the fine-tuned models,
in the median by fewer than twenty tokens.

These episodes succeed far less often than the others. The loss of the first moves is only part of
the reason, because at least half of the failures occur before the context is full. Long episodes
are often those in which the agent has already made an error or taken a detour. The influence of the
sliding window is visible in the type of error. Collisions with obstacles are almost absent just
before the context is full and account for a fifth to a third of the first violations after that
point.

To estimate the effect on success, we constructed a second evaluation set of $2{,}000$ missions for
each of the two worlds, in which the planned trajectory of a mission is limited to $1{,}800$ tokens.
On these sets fewer than half as many episodes exceed the context, and strict success is $5$ to
$8$\pp{} higher for the base and fine-tuned models of both worlds. Part of the difference is due to
the smaller number of goals per mission. At equal numbers of goals it is $4$ to $6$\pp. The gain
from fine-tuning is similar on both kinds of evaluation set.

\FloatBarrier
\subsection{Errors on the five worlds}
\label{app:violshare}

The errors of the five base models of the 49-goal corpus are distributed similarly on all
worlds, although strict success differs widely (\cref{tab:violshare}). The validation losses in
the table cannot be compared between worlds, because they depend mainly on how predictable the
routes of the planner are on each map.

\begin{table}[!htb]
\centering
\small
\begin{tabular}{lcccccc}
\toprule
& world 43 & world 44 & world 45 & world 46 & world 47 & \textbf{mean} \\
\midrule
\multicolumn{7}{l}{\emph{Share of all violations by type (\%)}} \\
move into obstacle       & $27.9$ & $26.8$ & $28.8$ & $31.1$ & $18.2$ & $26.6$ \\
action missing resources & $21.6$ & $27.5$ & $25.5$ & $21.4$ & $31.3$ & $25.5$ \\
action in wrong biome    & $23.2$ & $14.0$ & $14.5$ & $16.2$ & $19.9$ & $17.6$ \\
goal not achieved        & $10.1$ & $12.5$ & $10.7$ & $9.0$  & $12.0$ & $10.9$ \\
stopped before goal      & $8.8$  & $10.5$ & $9.1$  & $6.7$  & $9.6$  & $8.9$ \\
move out of bounds       & $6.9$  & $6.4$  & $9.7$  & $13.0$ & $6.5$  & $8.5$ \\
\midrule
Strict success (\%) & $31.88$ & $43.37$ & $28.63$ & $32.50$ & $20.53$ & $31.38$ \\
Validation loss & $0.5752$ & $0.4471$ & $0.4487$ & $0.4305$ & $0.5808$ & --- \\
\bottomrule
\end{tabular}
\caption{Base models of the 49-goal corpus on their evaluation sets: share
of all violations by type, with strict success (from \cref{tab:seeds}) and
the loss on a fixed set of examples from each world's own validation split.
Budget exhaustion (below $3\%$ of violations everywhere) is omitted.}
\label{tab:violshare}
\end{table}

Fine-tuning improves the quantities that enter the reward. Averaged over the fifteen runs of
\cref{tab:seeds}, the share of episodes with all goals achieved rises by $11$\pp. Illegal moves and
actions in the wrong biome, which do not enter the reward, become slightly more frequent, and the
total number of violations per episode increases by about a tenth.

\FloatBarrier
\subsection{Checkpoints of a pretraining run}
\label{app:series}

\Cref{tab:series} gives the values shown in \cref{fig:basequality}. The final checkpoint of the
second pretraining run was fine-tuned with two seeds and each of the earlier checkpoints with one.
The checkpoints of the third run were evaluated without fine-tuning, except for the final one
(\cref{tab:pretrainseeds}). The success of the third run decreases significantly over the last
$5{,}000$ steps (McNemar's test, $p\approx10^{-6}$), and its validation loss increases over the same
interval.

\begin{table}[!htb]
\centering
\small
\begin{tabular}{rrrrrrr}
\toprule
& \multicolumn{4}{c}{\textbf{Second pretraining run}} & \multicolumn{2}{c}{\textbf{Third pretraining run}} \\
\cmidrule(lr){2-5}\cmidrule(lr){6-7}
\textbf{Step} & Val.\ loss & Base & After GRPO & Gain & Val.\ loss & Base \\
\midrule
$30{,}000$ & $0.5768$ & $3.20\%$  & $5.40\%$  & $+2.2$ $[1.1,3.4]$ & $0.5769$ & $0.85\%$ \\
$35{,}000$ & $0.5765$ & $5.40\%$  & $7.50\%$  & $+2.1$ $[0.6,3.6]$ & $0.5768$ & $2.85\%$ \\
$40{,}000$ & $0.5759$ & $7.40\%$  & $22.10\%$ & $+14.7$ $[12.7,16.7]$ & $0.5758$ & $12.10\%$ \\
$45{,}000$ & $0.5754$ & $21.75\%$ & $30.55\%$ & $+8.8$ $[6.5,11.1]$ & $0.5752$ & $23.00\%$ \\
$50{,}000$ & $0.5750$ & $32.95\%$ & $41.95\%$ & $+9.0$ $[6.0,11.6]$ & $0.5760$ & $17.15\%$ \\
\bottomrule
\end{tabular}
\caption{Checkpoints of the second and third pretraining runs on world $43$
(evaluation set, goal-only prompts, $2{,}000$ missions), for the second run
before and after fine-tuning. The validation loss is computed on the fixed validation set, and gains are in percentage points with $95\%$ intervals over
missions.}
\label{tab:series}
\end{table}

\FloatBarrier
\subsection{Withheld goal pairs}
\label{app:pairs}

\paragraph{Choice of pairs.}
The ten pairs were selected automatically from the corpus of world $43$ (\cref{tab:pairlist}). Both
goals of a pair belong to the more frequent half of the $49$ goals, and neither produces anything
that the other requires, directly or through intermediate steps, so that neither can occur in the
plan of the other. Each goal belongs to one pair only. Among the pairs that satisfy these conditions
we chose those that occur together most often, with a preference for combinations of biomes not yet
represented.

\begin{table}[!htb]
\centering
\small
\begin{tabular}{llr}
\toprule
\textbf{Goal pair} & \textbf{Biomes} & \textbf{Missions with both} \\
\midrule
Rim the wheels with iron / Grind a prism & Mountains, Mountains & $12.1\%$ \\
Build a roof frame / Build hull ribs & Forest, Forest & $11.5\%$ \\
Engrave runes / Assemble a propeller & Volcano, Forest & $11.2\%$ \\
Lay a mosaic floor / Build a smelting hearth & Mountains, Volcano & $10.9\%$ \\
Build spiral stairs / Lay piping & Mountains, Mountains & $10.6\%$ \\
Prepare potions / Mount a relic casing & Swamp, Mountains & $10.0\%$ \\
Carve a sarcophagus / Build a gondola & Mountains, Forest & $9.9\%$ \\
Tile the roof / Build a dome & Mountains, Mountains & $9.6\%$ \\
Raise a brick wall / Turn a column & Plains, Mountains & $9.5\%$ \\
Brew a grand elixir / Plank the hull & Swamp, Forest & $8.3\%$ \\
\bottomrule
\end{tabular}
\caption{The ten withheld goal pairs, with the share of missions of the
original corpus of world $43$ that contain both goals.}
\label{tab:pairlist}
\end{table}

\paragraph{Corpus and evaluation sets.}
The new corpus was generated with the sampler, the planner and the random seeds of the original one.
The only difference is that a goal is skipped if it would complete a withheld pair in the mission.
None of the two million missions of the new corpus contains a withheld pair, and the mean number of
goals decreases slightly, from $13.6$ to $13.0$. The RL prompt set ($1{,}000$ missions) and the
control set ($2{,}000$) were constructed like the usual held-out sets, with the same skipping rule.
The set with withheld pairs ($2{,}000$) contains only missions with at least one such pair. No two of these sets share a goal set with each other or with the corpus. A further set of $1{,}000$ missions with withheld pairs supplied the prompts for the fine-tuning runs in the last row of \cref{tab:pairs}.

\paragraph{Difficulty of the pairs and size of the missions.}
The base model of world $43$ in \cref{tab:seeds}, which has seen the pairs in training, solves
$36.5\%$ of the missions that contain one of them and $37.6\%$ of those that contain none
(second evaluation set of \cref{app:window}), so that the pairs themselves are hardly more
difficult than other combinations. Missions with a withheld pair have more goals, $14.2$ on
average compared with $13.0$ in the control set, because a larger mission is more likely to
contain a pair. At equal numbers of goals the difference in success remains, at $20.3\%$ and
$33.9\%$ (\cref{tab:pairs-goals}).

\begin{table}[!htb]
\centering
\small
\begin{tabular}{rrrrr}
\toprule
& \multicolumn{2}{c}{\textbf{With a withheld pair}} & \multicolumn{2}{c}{\textbf{Control}} \\
\cmidrule(lr){2-3}\cmidrule(lr){4-5}
\textbf{Goals} & Episodes & Strict & Episodes & Strict \\
\midrule
$11$ & $237$     & $22.8\%$ & $729$     & $34.7\%$ \\
$12$ & $669$     & $20.2\%$ & $1{,}296$ & $33.9\%$ \\
$13$ & $1{,}122$ & $23.2\%$ & $1{,}503$ & $35.1\%$ \\
$14$ & $1{,}440$ & $18.4\%$ & $1{,}179$ & $34.4\%$ \\
$15$ & $1{,}179$ & $20.4\%$ & $651$     & $33.8\%$ \\
$16$ & $753$     & $13.5\%$ & $243$     & $26.7\%$ \\
\midrule
weighted & & $20.3\%$ & & $33.9\%$ \\
\bottomrule
\end{tabular}
\caption{Base model's strict success by number of goals, on missions with a
withheld pair and on control missions (prompt formats pooled, sizes with at
least $150$ episodes in both sets). The last row weights each size by the
smaller of its two episode counts.}
\label{tab:pairs-goals}
\end{table}

\paragraph{Effect of fine-tuning.}
The five fine-tuning seeds differ in the overall quality of the resulting model, and a seed that
performs well on one set also performs well on the other. In percentage points the gain is larger on
the control set for every seed, by $3.7$\pp{} on average ($95\%$ interval $[0.9,6.5]$). Relative to
the respective base success the two gains are equal within the uncertainty, with a mean difference of
$-0.2$ percentage points ($[-4.6,+4.2]$).

Success decreases further with the number of withheld pairs in a mission, to $7.3\%$ for three
or more (\cref{tab:pairs-count}), compared with $26.7\%$ for control missions of sixteen goals
(\cref{tab:pairs-goals}).

\begin{table}[!htb]
\centering
\small
\begin{tabular}{lrrrr}
\toprule
\textbf{Withheld pairs in the mission} & \textbf{Missions} & \textbf{Mean goals} & \textbf{Base model} & \textbf{After GRPO} \\
\midrule
one           & $1{,}165$ & $13.6$ & $23.9\%$ & $28.7\%$ \\
two           & $575$     & $14.7$ & $12.8\%$ & $17.8\%$ \\
three or more & $260$     & $16.0$ & $7.3\%$  & $8.3\%$ \\
\bottomrule
\end{tabular}
\caption{Strict success by the number of withheld pairs in a mission (set
with withheld pairs, prompt formats pooled). The fine-tuned column is the
mean of five seeds.}
\label{tab:pairs-count}
\end{table}

\FloatBarrier
\section{Fine-tuning on the model's own successes}
\label{app:selfdist}

This appendix describes the two forms of imitation discussed in \cref{sec:results:ft}, of which
the first follows expert iteration and its variants \citep{anthony2017exit,zelikman2022star}.

\subsection{Rounds of imitation}

In each round we sampled eight rollouts per prompt from the current model, for missions of the RL
prompt set in all three prompt formats, and retained the rollouts that the replay checker accepts
without violation. Pretraining was then continued from the current model on examples drawn with
probability $0.3$ from the retained rollouts and $0.7$ from the original corpus. The continuation uses
the loss of \cref{eq:pretrain} without a KL term, a fresh optimiser, and a learning rate that is warmed
up to $3\times10^{-6}$ and decays to $3\times10^{-7}$. The number of steps was set so that each
retained rollout is drawn about four times, with a minimum of $20$ steps.

We ran three rounds of each of three variants. The first uses all $1{,}000$ missions, that is
$24{,}000$ rollouts, in every round and computes the loss on every token. The second differs from it
only in that the loss on the retained rollouts is restricted to action tokens. The third uses $44$
missions per round, so that its three rounds together require about as many rollouts as a GRPO run of
$200$ steps. The first round of the first two variants uses the same set of rollouts. Each variant was
run once.

\begin{table}[!htb]
\centering
\small
\begin{tabular}{lrrrr}
\toprule
\textbf{Variant and round} & \textbf{Rollouts} & \textbf{Kept} & \textbf{Steps} & \textbf{Strict success} \\
\midrule
loss on every token, round $1$ & $24{,}000$ & $4{,}849$ ($20.2\%$) & $253$ & $22.72\%$ \\
loss on every token, round $2$ & $24{,}000$ & $5{,}297$ ($22.1\%$) & $276$ & $21.37\%$ \\
loss on every token, round $3$ & $24{,}000$ & $5{,}065$ ($21.1\%$) & $264$ & $21.58\%$ \\
\midrule
loss on action tokens, round $1$ & $24{,}000$ & $4{,}849$ ($20.2\%$) & $253$ & $30.42\%$ \\
loss on action tokens, round $2$ & $24{,}000$ & $7{,}560$ ($31.5\%$) & $394$ & $31.02\%$ \\
loss on action tokens, round $3$ & $24{,}000$ & $7{,}553$ ($31.5\%$) & $394$ & $1.55\%$ \\
\midrule
$44$ missions, round $1$ & $1{,}056$ & $207$ ($19.6\%$) & $20$ & $18.73\%$ \\
$44$ missions, round $2$ & $1{,}056$ & $198$ ($18.8\%$) & $20$ & $20.25\%$ \\
$44$ missions, round $3$ & $1{,}056$ & $231$ ($21.9\%$) & $20$ & $21.10\%$ \\
\midrule
base model & & & & $18.83\%$ \\
GRPO (seed $42$, mean of three seeds) & $3{,}200$ & & $200$ & $50.53\%$, $52.9\%$ \\
\bottomrule
\end{tabular}
\caption{Iterated fine-tuning on the model's own flawless rollouts (34-goal
corpus). Strict success is measured on the evaluation set after each round,
prompt formats pooled. ``Kept'' is the number of flawless rollouts and their
share.}
\label{tab:selfdist}
\end{table}

\Cref{tab:selfdist} gives the results. With the loss on every token, strict success increases by
$3.9$\pp{} in the first round and does not improve in later rounds. With the loss on action tokens the
first round gains $11.6$\pp{} ($95\%$ interval $10.1$ to $13.1$), significantly more than with the loss
on every token. The second round yields no further improvement, and in the third the model collapses.

The collapse develops gradually (\cref{tab:selfdist-drift}). From the first round onwards the
model generates fewer and fewer moves, whereas their number does not change when the loss
covers every token. A loss that is computed only where the next token is an action can raise
the probability of acting but not that of moving on, and the examples from the original corpus,
for which the full loss is used, compensated this bias for two rounds only. After the third
round the model generates $43\%$ fewer moves and $42\%$ more actions than the base model, only
about half of its actions are legal, and the most frequent first violation is an action in the
wrong biome, performed before the agent has arrived. The initial gain and the later collapse
are probably two stages of the same change, which the validation loss does not reveal.

\begin{table}[!htb]
\centering
\small
\setlength{\tabcolsep}{4pt}
\begin{tabular}{lrrrrr}
\toprule
\textbf{Model} & \textbf{Moves} & \textbf{Actions} & \textbf{Legal} & \textbf{Strict} & \textbf{Val.\ loss} \\
\midrule
base model & $9.73$\,M & $2.14$\,M & $99.2\%$ & $18.83\%$ & $0.6350$ \\
loss on every token, rounds $1$--$3$ & $9.73$--$9.74$\,M & $2.14$\,M & $99.2\%$ & $21.4$--$22.7\%$ & --- \\
loss on action tokens, round $1$ & $8.70$\,M & $2.15$\,M & $99.3\%$ & $30.42\%$ & $0.6404$ \\
loss on action tokens, round $2$ & $8.01$\,M & $2.16$\,M & $99.1\%$ & $31.02\%$ & $0.6416$ \\
loss on action tokens, round $3$ & $5.51$\,M & $3.03$\,M & $53.2\%$ & $1.55\%$ & $0.6415$ \\
\midrule
GRPO (seeds $43$, $44$) & $9.76$--$9.79$\,M & $2.16$--$2.17$\,M & $99.2$--$99.5\%$ & $53.0$--$55.2\%$ & --- \\
\bottomrule
\end{tabular}
\caption{Tokens generated in the $6{,}000$ evaluation episodes (34-goal
corpus) after imitation of the model's own successes, with GRPO for
comparison. ``Legal'' is the share of legal actions. The loss is given for the fixed validation set, where it was measured.}
\label{tab:selfdist-drift}
\end{table}

\FloatBarrier
\subsection{Non-negative weights in GRPO}

The rounds of imitation differ from GRPO in several respects besides the absence of failed rollouts.
They train offline on a mixture with the original corpus, with a different learning rate and without the
KL term. We therefore also modified GRPO itself, replacing the weights $A_i$ in \cref{eq:loss} and
leaving all other settings unchanged. In the variant \emph{flawless only}, a rollout has weight $1$ if it
is flawless and $0$ otherwise. In the variant \emph{positive part}, negative values of the standardised
advantage are set to zero. In both cases a gradient step can raise the probability of a rollout but not
lower it.

\begin{table}[!htb]
\centering
\small
\begin{tabular}{lcccc}
\toprule
\textbf{Weights} & \textbf{Seed 42} & \textbf{Seed 43} & \textbf{Seed 44} & \textbf{Mean} \\
\midrule
group advantage (GRPO) & $50.53\%$ & $52.97\%$ & $55.15\%$ & $52.9\%$ \\
positive part          & $20.68\%$ & $11.37\%$ & $20.87\%$ & $17.6\%$ \\
flawless only          & $14.15\%$ & $3.53\%$  & $16.00\%$ & $11.2\%$ \\
\midrule
base model & & & & $18.83\%$ \\
\bottomrule
\end{tabular}
\caption{GRPO with non-negative weights (34-goal corpus,
evaluation set, prompt formats pooled). Each cell is the checkpoint selected
by the probe.}
\label{tab:advmodes}
\end{table}

Neither variant leads to a substantial improvement (\cref{tab:advmodes}). With the positive part of the
advantage, two of the three seeds end slightly above the base model and one well below it. With flawless
rollouts only, all three end below it. On the probe, all six runs reached their best score at step $25$ or $50$ and declined
afterwards. Results below the base model are possible because step $25$ is the earliest
checkpoint that can be selected. As in the rounds of imitation, the models generate fewer moves
than the base model ($9.56$ to $9.60$ million in the $6{,}000$ evaluation episodes, compared
with $9.73$ million), whereas the GRPO models generate slightly more.

The decline may be caused by the absence of negative weights or by the smaller number of
rollouts that contribute to a step, which our experiments do not distinguish. Of the sixteen
rollouts of a step, GRPO uses all, the positive part of the advantage about seven, and the
restriction to flawless rollouts fewer than two.

\section{Reproducibility}
\label{app:repro}

\paragraph{Code and data.}
The code is available at \url{https://github.com/iconrnd/llmrl}. It comprises the world, the mission
sampler and the planner, the tokeniser, the model with its training and fine-tuning code, and the replay
checker. The corpora are not distributed, but they can be regenerated deterministically from the
generator configuration and the world seeds in the repository. For the five 49-goal corpora we verified
that regeneration reproduces the tokenised validation split byte for byte.

\paragraph{Determinism.}
All stochastic components are seeded, with seed $42$ for training, data splits and rollouts unless stated
otherwise. Repeating the evaluation of the base model of the 34-goal corpus reproduced all $6{,}000$
episodes exactly. Fine-tuning is not exactly reproducible, which we attribute to small differences in GPU arithmetic that eventually change a sampled token. In a repetition of the run on world $44$ with fine-tuning seed $42$, the
rollouts were identical for $11$ steps and differed afterwards. The repeated run selected its checkpoint at
step $50$ instead of $75$ and reached a strict success of $51.15\%$ instead of $53.90\%$ (difference
$-2.8$\pp, $95\%$ interval $-4.4$ to $-1.2$). The variation between fine-tuning seeds reported in this paper therefore includes the effect of
this non-determinism.

\paragraph{Compute.}
Every experiment runs on a single NVIDIA GH200 GPU (120\,GB) in \texttt{bfloat16}. A pretraining run of
$50{,}000$ steps takes about $48$ hours, a GRPO run with its evaluation $4$ to $9$ hours, and an evaluation
of $6{,}000$ episodes about $4$ hours. The recorded usage amounts to about $1{,}800$ GPU-hours. Data
generation, some evaluation jobs and the hyperparameter search are not included in this figure.

\end{document}